\documentclass[11pt]{article}

\usepackage[preprint]{acl}

\usepackage{times}
\usepackage{latexsym}
\usepackage[T1]{fontenc}
\usepackage[utf8]{inputenc}
\usepackage{microtype}
\usepackage{inconsolata}
\usepackage{graphicx}
\usepackage{booktabs}
\usepackage{placeins}
\usepackage{tabularx}
\usepackage{amsmath,amssymb}
\usepackage{xcolor}
\usepackage{algorithm}
\usepackage[noend]{algpseudocode}

\newcommand{\repourl}{\url{https://anonymous.4open.science/r/prompt-steering/}}

\title{ShotAlign: Improving Prompt Format Robustness with Activation Steering}

\author{Branislav Pecher$^\dagger$, Jan Cegin$^\dagger$, Robert Belanec$^{\spadesuit}$$^\dagger$, Simon Ostermann$^\clubsuit$ \\
$^\dagger$ Kempelen Institute of Intelligent Technologies, Bratislava, Slovakia\\
 \texttt{branislav.pecher@kinit.sk, jan.cegin@kinit.sk, robert.belanec@kinit.sk}\\
$^{\spadesuit}$ Faculty of Information Technology, Brno University of Technology, Brno, Czechia \\
$^\clubsuit$ German Research Institute for Artificial Intelligence (DFKI), Saarbr\"{u}cken, Germany \\
    \texttt{simon.ostermann@dfki.de} \\
}

\begin{document}
\maketitle

\begin{abstract}
Changing only the format of a prompt, such as its casing, separators or option layout, can change the accuracy of a large language model (LLM) by tens of points, even when the instruction itself stays the same. Few-shot demonstrations remove most of this spread, but at a cost of multiple demonstrations in every prompt and inference call. We propose ShotAlign, a training-free method that adds one steering vector per format to the model's hidden states at inference time, moving the hidden state of a zero-shot prompt to the few-shot state of its template. It needs only a few demonstrations and labelled questions per format, and answers each query with a single zero-shot forward pass. Across 8 open models and 10 datasets, ShotAlign cuts the median spread between the best and worst formats from 17.4 to 3.9 points on multiple-choice question answering (MCQA) and from 16.0 to 7.2 on classification, and beats calibration and steering baselines in most model-dataset combinations, at less than twice the zero-shot cost. Although the few-shot prompt still adds more accuracy, \textbf{ShotAlign gives most of few-shot robustness without paying for the demonstrations in every prompt}.
\end{abstract}

\section{Introduction}
\label{sec:intro}

\begin{figure}[t]
\centering
\includegraphics[width=\columnwidth]{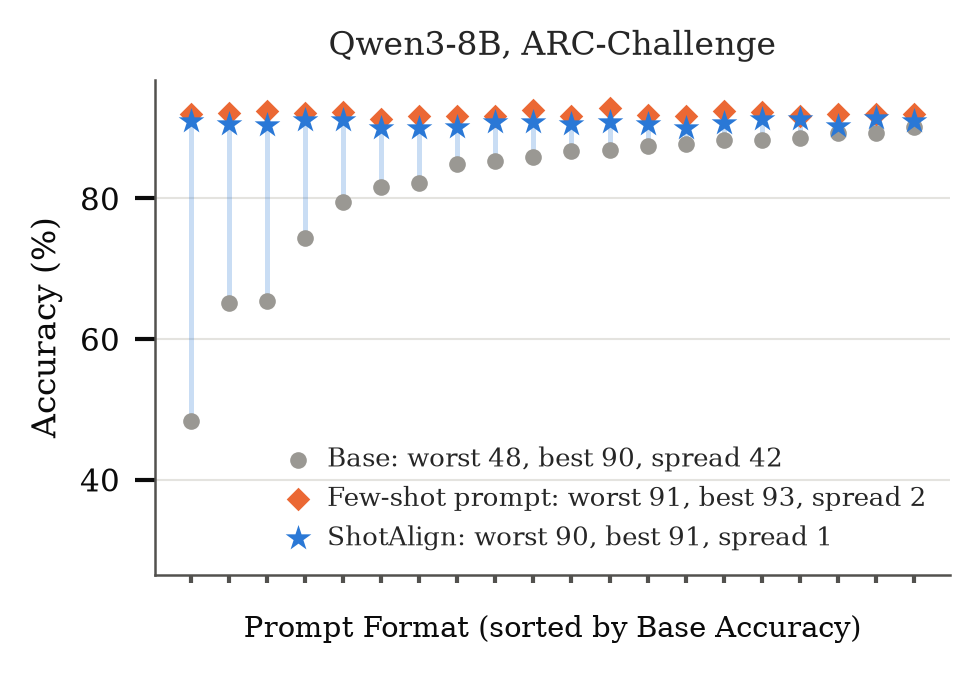}
\caption{Accuracy of Qwen3-8B on ARC-Challenge in 20 meaning-preserving formats of the same prompt, sorted by the accuracy without steering (Base). The few-shot prompt removes the 42-point spread at the cost of demonstrations in every query, while ShotAlign, a zero-shot prompt with one steered layer, brings every format to similar performance. \textbf{Steering gives most of the format robustness of demonstrations without adding them to the prompt.}}
\label{fig:teaser}
\end{figure}

Large language models (LLMs) have been found to be sensitive to small changes to the phrasing or format of the prompt they are instructed with. Asking the same multiple-choice question twice, once ending with ``Answer:'' and once with ``answer -'', often gives two different answers. Such meaning-preserving changes to the format of a prompt (casing, separators, spacing or option layout) can move accuracy by up to 76 points~\citep{sclar2024quantifying}, can push strong models to random chance~\citep{voronov2024mind} and reorder model rankings in benchmarks~\citep{su2025single, alzahrani2024benchmarks, habba2025dove}. Across the 8 models and 10 datasets we study, the best and worst of 20 formats of one complete instruction differ by a median of 17.4 points on MCQA and 16.0 on classification, and by up to 42 points in the example in Figure~\ref{fig:teaser}. As the format is often fixed by legacy templates or evaluation harnesses that the user cannot control, a model should give the same answer however a question is formatted.

Prompts for the same task can differ in content, such as a missing label list or answer cue, in their wording or in their format. Missing information changes what the prompt asks rather than how it is asked, and while rewording the instruction has been reported to change accuracy~\citep{mizrahi2024state,habba2025dove}, we find that once the prompt is well-specified, the effect is much smaller than that of format. In this study, we therefore \textbf{focus on format sensitivity, the variation that remains once a prompt is well-specified}, and analyse the other two for completeness. Few-shot demonstrations were found to remove most of this sensitivity~\citep{pecher2026revisiting}, but they must be processed with every query. Ensembling over formats~\citep{voronov2024mind} costs one forward pass per format, while consistency training~\citep{hejabi2026flip} needs a fine-tuning run per model and task. Output calibration~\citep{zhao2021calibrate,zhou2024batch}, a cheaper solution, is still one of the most reliable fixes among robustness methods~\citep{seleznyov2025punctuation}, but removes only part of the sensitivity.  Activation steering, which adds vectors to the residual stream at inference~\citep{li2025implicit,kwon2026distributional,stolfo2025improving,ostermann2026weights}, could serve as a cheap alternative, as it adds no tokens to the prompt, but has not yet been used for format sensitivity.

In this paper, we ask \textit{whether the robustness of demonstrations can be obtained through steering at minimal additional cost}. We argue that the difference between two formats of the same prompt is mostly a constant offset in the residual stream, in line with analyses that trace prompt sensitivity to differences in hidden states~\citep{liu2026understanding}. In a direct measurement on a subset of models and tasks, this offset explains about 92\% of the variation across formats (Section~\ref{sec:ablations}). As a constant offset can be removed by adding a constant vector, we propose \textbf{ShotAlign}, which creates a steering vector that shifts the hidden state of a zero-shot prompt towards the few-shot state of its template (Figure~\ref{fig:schematic}). It needs few demonstrations, 10 unlabelled questions per format and 50 labelled questions to build the vector, no training and no extra tokens at inference. As illustrated in Figure~\ref{fig:teaser}, \textbf{ShotAlign moves every format towards the accuracy of the few-shot prompt, while answering each query with a single zero-shot forward pass}, giving most of the robustness of demonstrations without paying for them in every prompt. 

Our main contributions and findings are\footnote{To support replicability, we provide the source code of our experiments at \repourl.}:

\begin{itemize}
\item We propose ShotAlign, a training-free method that reduces prompt format sensitivity by shifting the hidden state of a zero-shot prompt to the few-shot state of its template. Across 8 models (ranging from 3B to 32B) and 10 datasets, it removes most of the spread across formats (from 17.4 to 3.9 points on MCQA and from 16.0 to 7.2 on classification). At the same time it gives most of the robustness of the few-shot prompt at a fraction of its cost.
\item We show that the few-shot part of the vector transfers across datasets, especially between different MCQA datasets or from MCQA to classification datasets.
\item We analyse missing information and wording on the same models and datasets, showing that missing information is best fixed in the text and that wording matters less than format. From these findings, we derive practical recommendations regarding prompt sensitivity.
\end{itemize}

\section{Related Work}
\label{sec:related-work}

\paragraph{Prompt Format Sensitivity.} Large language models are sensitive to meaning-preserving changes of their prompt templates, such as different separators, casing, example delimiters, option order, answer tokenisation or spacing, leading to large accuracy changes~\citep{sclar2024quantifying, su2025single, pezeshkpour2023order, zheng2024large, sanzguerrero2025gap, habba2025dove}, persisting even in frontier models~\citep{lior2025reliableeval,romanou2026brittlebench}. The best template does not transfer across models~\citep{voronov2024mind}, and neither scale nor instruction tuning removes the sensitivity~\citep{sun2024evaluating,chatterjee2024posix}. As a result, single prompt evaluation is considered unreliable~\citep{mizrahi2024state,polo2024efficient,alzahrani2024benchmarks, habba2025dove}. Similarly, paraphrasing and missing information in prompts are other sources of prompt sensitivity~\citep{pecher2026revisiting,yang2025prompts, habba2025dove, mizrahi2024state}.

To deal with this sensitivity, calibration corrects the label prior of each prompt using content-free inputs~\citep{zhao2021calibrate}, the domain context~\citep{fei2023mitigating}, the evaluated batch~\citep{zhou2024batch} or labelled centroids in hidden space~\citep{cho2025token}, and PriDe~\citep{zheng2024large} corrects the option-ID bias in multiple-choice question answering. A large-scale comparison found batch calibration to be the most reliable method~\citep{seleznyov2025punctuation}. Ensembling averages predictions over multiple prompt templates~\citep{arora2023ama,voronov2024mind} or few-shot demonstrations in varied formats~\citep{ngweta2025towards}. Training can make prompt variants agree, through consistency regularisation and prompt-agnostic fine-tuning~\citep{zhou2022prompt,qiang2024prompt,wei2025paft}, soft prompts~\citep{sun2024evaluating}, or Flip-Flop Consistency (F2C)~\citep{hejabi2026flip}, which combines a majority-vote loss with alignment of the variants' hidden representations. Finally, few-shot demonstrations often reduce format sensitivity~\citep{chatterjee2024posix,zhuo2024prosa,habba2025dove, pecher2026revisiting}.

\paragraph{Activation Steering.} Adding a simple mean-difference vector (DiffMean) to the residual stream steers the behaviour of large language models~\citep{turner2023steering,zou2023representation,li2023inference,rimsky2024steering,jorgensen2023improving,im2025unified,wu2025axbench}, with the vector added unscaled in~\citet{marks2023geometry}, although the effect varies across inputs~\citep{braun2025understanding}. Recent work makes the strength depend on the input~\citep{hsu2026contextual,gurgurov2026compositional}, turns vectors into weight edits~\citep{perin2026training}, and frames steering as a local and reversible form of adaptation~\citep{ostermann2026weights}. 

Such vectors can stand in for parts of the prompt at zero-shot inference. Task vectors~\citep{hendel2023incontext} and function vectors~\citep{todd2024function} are extracted from few-shot prompts, in-context vectors~\citep{liu2024incontext} shift states towards those of the demonstrations, and task vectors can be learned by gradient descent~\citep{yang2026learned}. Instead of one vector, Implicit In-context Learning (I2CL)~\citep{li2025implicit} injects a context vector at every layer, and Linear Task Vector (LTV)~\citep{kwon2026distributional} fits a linear map from zero-shot to few-shot hidden states. Beyond demonstrations,~\citet{stolfo2025improving} steer with the difference between prompts with and without an instruction. Most of these methods aim to improve accuracy rather than robustness, and use one vector or map for all prompts. In addition, such static vectors can fail when the output depends on interactions with the input~\citep{xiong2026task} or when attention over the demonstrations depends on the query~\citep{han2026revisiting}.

The vector built by our proposed method, ShotAlign, is specific to each prompt format, combining a few-shot shift shared by all formats, as in in-context vectors, with MeanAlign, which removes the format's offset. Unlike calibration, ShotAlign corrects the hidden state rather than the output, and unlike consistency training it needs no training, its target belongs to no single format, and an unseen format needs only 10 unlabelled questions. Closest to our work,~\citet{liu2026understanding} patch the hidden state of one prompt variant with that of another for the same query, which needs the query processed in both prompts and serves as a diagnostic tool. ShotAlign turns this into a test-time method, as it needs only per-format means and moves every format towards a few-shot state.

\section{ShotAlign: Prompt Robustness With Activation Steering}
\label{sec:method}

\begin{figure*}[t]
\centering
\includegraphics[width=.95\textwidth]{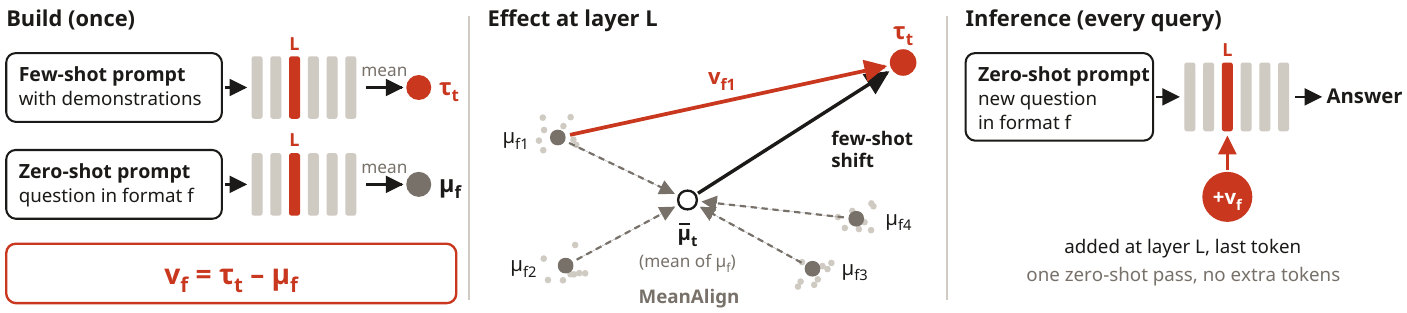}
\caption{Overview of ShotAlign. The steering vector $v_f$ is the difference between the mean few-shot state $\tau_t$ of template $t$ and the mean zero-shot state $\mu_f$ of its format $f$, shown in red for $f_1$. It equals MeanAlign (dashed), which moves each format to the template's zero-shot mean $\bar{\mu}_t$, followed by the few-shot shift (black), which is the same for all formats.}
\label{fig:schematic}
\end{figure*}

Each task, whether multiple-choice question answering or classification, is posed through a prompt template $t$. Each such template can be rendered in many formats $f \in F(t)$ that differ only in surface choices, such as casing, separators, spacing, layout of items and options or other meaning-preserving changes. For example, one format may list the options as ``A.'' and end with ``Answer:'', while another lists them as ``(a)'' and ends with ``answer -'' (examples of templates and formats are in Appendix~\ref{app:prompts}). We assume the format of the prompt is known (or observable) and a few unlabelled questions ($q$, i.e., the instantiation of format $f$ with a specific observation) in that format are available. In addition, we assume a few labelled demonstrations for the task (two per class, to construct a few-shot prompt) in any format and 50 labelled development questions (to choose a layer to steer) are available. Let $h_f(q)$ be the residual-stream state at the output of layer $L$ and at the last token of the prompt (where the label is predicted) when question $q$ is asked zero-shot in format $f$, and $h^{\mathrm{icl}}_g(q)$ the same state for the few-shot in-context learning prompt in format $g$.

ShotAlign estimates two means to construct the steering vector (Figure~\ref{fig:schematic}). First, the zero-shot mean of format $f$ over a small set $Q$ of unlabelled questions: 
$$
\mu_f = \frac{1}{|Q|}\sum_{q \in Q} h_f(q)
$$
Averaging these means over the formats of the template gives its zero-shot mean, $\bar{\mu}_t = \frac{1}{|F(t)|}\sum_{f \in F(t)} \mu_f$. We call $\mu_f - \bar{\mu}_t$ the \emph{offset} of format $f$, i.e., how far its zero-shot states lie, on average, from those of the other formats of the template. These offsets are the format sensitivity, as seen in the hidden states.

The second mean is the few-shot target of the template, pooled over a subset $G \subseteq F(t)$ of its formats:
$$
\tau_t = \frac{1}{|G|\,|Q|}\sum_{g \in G}\sum_{q \in Q} h^{\mathrm{icl}}_g(q) 
$$
Its value depends on which formats are in $G$, but the same $\tau_t$ is used for every format of the template. As $\tau_t$ is shared, it can be estimated from only a subset of the formats. How well this estimation works on subsets of smaller sizes is investigated in the ablation studies (Section~\ref{sec:ablations}).

At inference time, for a question $q$ in format $f$, we add vector $v_f = \tau_t - \mu_f$ to the residual-stream state $h_f(q)$, at the output of layer $L$ and the last prompt token only (at strength 1), and run a typical zero-shot forward pass. The cost per query therefore stays that of zero-shot prompting, while the build needs only forward passes over the unlabelled and dev questions, with no gradient steps (Section~\ref{sec:cost} and Appendix~\ref{app:cost}). On average over questions, the steered state becomes $\mu_f + v_f = \tau_t$, the same point for every format. As such, the offsets between formats are removed, and the zero-shot prompt is moved to where the few-shot prompt of its template would be, without the demonstrations being processed.

To separate what the vector does, we utilise $\bar{\mu}_t$, which gives the decomposition of vector $v_f = (\tau_t - \bar{\mu}_t) + (\bar{\mu}_t - \mu_f)$. The first part, the \textbf{few-shot shift}, is the same for every format and moves the template's zero-shot mean to its few-shot mean. The second, \textbf{MeanAlign}, differs per format and removes its offset by moving its mean to the template's zero-shot mean. As such, we can view vector $v_f$ as a two step process, first removing the differences between formats (through MeanAlign) and raising the accuracy of all formats alike (through the few-shot shift), in either order. In the ablation studies (Section~\ref{sec:ablations}), we apply each part alone and show that both are needed. Formally, ShotAlign is a difference-of-means steering vector~\citep{marks2023geometry,wu2025axbench}. However, rather than contrasting inputs with and without a single concept, it contrasts the zero-shot states of one format with the few-shot states of its template pooled over formats, so that it removes both the format's offset and the missing demonstrations. MeanAlign is mean-centring~\citep{jorgensen2023improving} applied across formats, while the few-shot shift plays the role of an in-context or task vector~\citep{hendel2023incontext,todd2024function}.

\paragraph{Choosing a layer to steer.} For the one-layer form, we choose $L$ per model and dataset on a dev split from a grid of 6 layers (between layers 8 and 28 of a 32-layer model, scaled to each model's depth), by worst-format accuracy. In the ablations (Section~\ref{sec:ablations}), we analyse how a fixed layer, fewer dev questions or a label-free rule (layer where few-shot and zero-shot means of the template differ most in direction) affect the performance.

\paragraph{Sequential ShotAlign.} As a single layer can leave part of the offset to reappear deeper, we also present a variant that applies the shift at each of the 6 grid layers in order, re-estimating $\mu_f$ at layer $l$ with the shifts of the earlier layers already applied (the target stays the unsteered few-shot state). It needs no layer selection and costs six passes over the unlabelled questions instead of one.

\section{Experimental Setup}
\label{sec:setup}

\paragraph{Models and datasets.} We use eight instruction-tuned models from different families and of different sizes: \textit{Llama-3.2-3B} and \textit{Llama-3.1-8B}~\citep{grattafiori2024llama3}, \textit{Qwen3-4B}, \textit{Qwen3-8B}, \textit{Qwen3-14B} and \textit{Qwen3-32B}~\citep{yang2025qwen3}, \textit{Ministral-3-8B}~\citep{liu2026ministral3} and \textit{Gemma-3-12B}~\citep{gemmateam2025gemma3}. We use 6 multiple-choice QA (MCQA) datasets, \textit{CommonsenseQA}~\citep{talmor2019commonsenseqa}, \textit{MMLU}~\citep{hendrycks2021mmlu}, \textit{MMLU-Pro}~\citep{wang2024mmlupro}, \textit{ARC-Challenge}~\citep{clark2018arc}, \textit{OpenBookQA}~\citep{mihaylov2018openbookqa} and \textit{PIQA}~\citep{bisk2020piqa}, and 4 classification datasets, \textit{SST-2}~\citep{socher2013recursive}, \textit{ISEAR}~\citep{scherer1994evidence}, \textit{TREC}~\citep{li2002learning} and \textit{MNLI}~\citep{williams2018broad}. From each dataset, we use 200 questions as the build set, 200 as the dev set (to select layers and hyperparameters) and the rest as the test set. Each pair of a model and a dataset is a \emph{cell}, giving 48 MCQA and 32 classification cells.

\paragraph{Prompt formats.} For each dataset, we use 20 complete instruction templates (task description, output format with the label list, answer cue) and 20 minimal templates that omit some of this information (used for the analysis of missing information in Appendix~\ref{app:missing-info}). Templates 0--9 are used to build the vectors and select configurations, and the rest for evaluation. To study the format sensitivity, we define 20 FormatSpread variants~\citep{sclar2024quantifying} of each of 4 held-out instruction templates (varying casing, separators, spacing, item and option layout). To study the sensitivity to wording, we treat the 20 instruction templates as paraphrases, i.e., different wordings of the same complete instruction. The few-shot prompt uses 2 demonstrations per class, rendered in the format of the query. Details and examples of the prompts are in Appendix~\ref{app:prompts}.

\paragraph{Evaluation.} We select the label (option letter for MCQA, label word for classification) with the highest probability at the last position. To measure robustness, we report the \textit{mean accuracy} over the formats, its \textit{spread} (difference between the best and the worst format) and the \textit{worst-format accuracy}, the latter two computed per template and averaged over the 4 templates. For comparisons, we report the median gains over the cells, and how many cells favour each method, using a two-sided sign test (Holm-corrected across baselines and metrics).

\paragraph{Baselines.} All gains are reported in comparison to the \textbf{Base} setting, i.e., the zero-shot prompt without any modification. As a reference, we use the \textbf{few-shot prompt} in the same format. We also compare with \textbf{Ensembling}, where the label scores are averaged across all 20 formats or 5 random formats, and with calibration, i.e., \textbf{Batch Calibration}~\citep{zhou2024batch}, \textbf{Contextual Calibration}~\citep{zhao2021calibrate} and \textbf{PriDe}~\citep{zheng2024large} (MCQA only). From steering, we compare with the \textbf{Instruction Vector} of~\citet{stolfo2025improving}, \textbf{I2CL}~\citep{li2025implicit} and \textbf{LTV}~\citep{kwon2026distributional}. Finally, we compare with \textbf{F2C}~\citep{hejabi2026flip}, which trains a LoRA adapter on 200 unlabelled questions in each format. As controls, we use norm-matched random vectors and a label-shift control that applies only ShotAlign's average shift of the label scores. The pseudocode of ShotAlign and the implementation details of all methods are in Appendix~\ref{app:implementation}.

\paragraph{ShotAlign builds.} We report two builds of one-layer ShotAlign. The \textbf{cheap build} uses 10 unlabelled questions per format, the target from 3 formats $\times$ 10 questions and the layer chosen on 50 dev questions in 20 formats. The \textbf{full build} uses 200 questions per format, the target from all 20 formats $\times$ 200 questions and the layer chosen on the full dev split. Sequential ShotAlign uses 100 questions per format and the same target as the full build.

\section{Steering For Prompt Format}
\label{sec:results}\label{sec:comparison}\label{sec:cost}

\begin{table*}[t]
\centering
\small
\setlength{\tabcolsep}{4pt}
\begin{tabularx}{\textwidth}{X>{\centering\arraybackslash}p{0.1\textwidth}*{4}{>{\centering\arraybackslash}p{0.066\textwidth}}@{\hspace{12pt}}*{4}{>{\centering\arraybackslash}p{0.066\textwidth}}}
\toprule
& & \multicolumn{4}{c}{\textbf{MCQA (48 cells)}} & \multicolumn{4}{c}{\textbf{Classification (32 cells)}} \\
\cmidrule(lr){3-6}\cmidrule(l){7-10}
\textbf{Method} & \textbf{Cost ($\times$ zero-shot)}$\downarrow$ & \textbf{Mean}$\uparrow$ & \textbf{Worst}$\uparrow$ & \textbf{Spread cut}$\uparrow$ & \textbf{Cheap better} & \textbf{Mean}$\uparrow$ & \textbf{Worst}$\uparrow$ & \textbf{Spread cut}$\uparrow$ & \textbf{Cheap better} \\
\midrule
\textbf{ShotAlign, cheap} & 1.7--1.8 & \underline{+3.8} & \underline{+13.2} & \underline{+12.4} & -- & \underline{+3.4} & \underline{+12.0} & \underline{+8.9} & -- \\
ShotAlign, full & 20--23 & +4.2 & +15.6 & +14.3 & 11/48* & +3.4 & +11.7 & +11.3 & 11/32 \\
ShotAlign, sequential & 14--17 & +4.1 & +15.2 & +14.3 & 14/48* & +4.9 & +12.5 & +11.6 & 5/32* \\ \midrule
Few-shot prompt & 4.9--6.7 & \textbf{+6.5} & \textbf{+18.1} & +15.2 & 3/48* & \textbf{+11.0} & \textbf{+20.1} & +13.2 & 2/32* \\
F2C (LoRA training) & 97--124 & +4.1 & +14.0 & +12.8 & 11/48* & +3.1 & +10.9 & +9.9 & 12/32 \\
Ensemble, 20 formats & 20 & +3.1 & +16.0 & \textbf{+17.4} & 10/48* & +2.4 & +13.1 & \textbf{+16.0} & 7/32* \\
Ensemble, 5 formats & 5.0 & +2.8 & +11.2 & +11.7 & 30/48 & +2.0 & +9.5 & +10.8 & 18/32 \\ \midrule
LTV & 12--15 & +1.8 & +5.6 & +5.7 & 44/48* & +6.1 & +14.7 & +10.9 & 7/32* \\
I2CL & 1.3--1.5 & $-$4.5 & +0.2 & +7.4 & 47/48* & $-$2.4 & $-$0.2 & +3.6 & 31/32* \\
Batch Calibration & 1.0 & +1.4 & +4.8 & +4.5 & 46/48* & +2.6 & +8.8 & +8.2 & 24/32 \\
Contextual calibration & 1.0 & $-$0.1 & $-$0.4 & $-$0.2 & 48/48* & $-$0.4 & 0.0 & +0.6 & 32/32* \\
PriDe (MCQA only) & 1.6 & +1.4 & +4.7 & +4.5 & 46/48* & -- & -- & -- & -- \\
Instruction Vector & 2.7--3.0 & $-$0.2 & $-$0.2 & $-$0.1 & 48/48* & 0.0 & $-$0.1 & 0.0 & 32/32* \\
\bottomrule
\end{tabularx}
\caption{Median change over Base in mean accuracy across formats and worst format, median reduction of the spread, and the number of cells where the cheap build of ShotAlign has the higher worst-format accuracy (* = sign test $p < 0.05$, Holm-corrected over all comparisons and metrics of the table, per task). Cost calculated as tokens processed to build the method and run 10000 queries, as a multiple of Base cost. The best results are \textbf{bold}, while the best among methods that cost at most twice the zero-shot cost are \underline{underlined}. \textbf{At less than twice the zero-shot cost, the cheap build of ShotAlign beats every calibration and steering baseline, except LTV on classification, while only the few-shot prompt gains more at a cost of 4.9--6.7 times zero-shot.}}
\label{tab:main-results}
\end{table*}

In this section, our goal is to answer \textit{how much format sensitivity ShotAlign removes compared to other baselines and at what cost}. Table~\ref{tab:main-results} compares the methods in accuracy and cost (results for each dataset-model combination in Appendix~\ref{app:full-results}), where the cost counts building the method once per model and dataset and answering 10000 queries, as a multiple of the zero-shot cost (details in Appendix~\ref{app:cost}).

\textbf{ShotAlign removes most of the format sensitivity.} The cheap build cuts the spread across formats from $17.4$ to $3.9$ points on MCQA and from $16.0$ to $7.2$ on classification, and raises both the worst-format and the mean accuracy, at one zero-shot forward pass per query. Two controls rule out trivial explanations: the vector of the full build beats a norm-matched random vector in every cell, and applying only its average shift of the label scores gives just $2.6$ (MCQA) and $0.8$ (classification) on the worst format, so the gain comes neither from perturbing the hidden state nor from a shift of the label prior.

\textbf{The full and sequential builds of ShotAlign beat the cheap build in most cells, but by small margins.} The full build brings the spread down to $3.5$ and $5.4$ (compared to $3.9$ and $7.2$ for the cheap build) and gains more in mean accuracy on MCQA ($4.2$ vs. $3.8$), but costs about 12 times as much as the cheap build. Sequential ShotAlign gains the same as the full build on MCQA and more on classification. On the worst format, both beat the cheap build by only $0.3$--$1.8$ points.

\textbf{ShotAlign beats calibration and steering baselines at similar costs on MCQA and in most classification cells.} On MCQA, the cheap build beats each of the baselines in almost every dataset-model combination. On classification, ShotAlign beats I2CL, contextual calibration and the Instruction Vector in almost every combination, and Batch Calibration in 24 (cheap build) and 26 (full build) out of 32 combinations. Only LTV gains more on classification ($14.7$ vs. $12.0$ on the worst format, with most of the benefits coming from TREC), but only with 100 or more questions per format (with 10, it gains only $2.3$).

\textbf{F2C and ensembling match the full build of ShotAlign, but at a much higher cost.} F2C has a similar median mean accuracy to the full build and is ahead of it on the worst format in 30 out of 48 and 19 out of 32 combinations (not significant), while the 20-format ensemble trails it in mean accuracy on MCQA. Both beat the cheap build in most combinations, but cost about $12$ (ensemble) and $60$ (F2C) times as much, and with 5 formats, the ensemble is level with the cheap build.

\textbf{The few-shot prompt remains the best at reducing format spread and increasing accuracy.} ShotAlign trails it by $3$--$4$ points in spread reduction, by $3$--$8$ points in mean accuracy (most on classification, where the demonstrations also show the meaning of the labels) and by $5$--$8$ points on the worst format. However, \textbf{ShotAlign keeps half or more of the few-shot prompt's gain in mean accuracy} (a median over all cells of 65\% on MCQA and 50\% on classification for the cheap build, and 72\% and 50\% for the full build), while the few-shot prompt costs $3$--$4$ times as much, and the cheap build becomes cheaper than it after about $1300$--$2000$ queries. As such, \textbf{most of the robustness of ShotAlign is available at less than twice the zero-shot cost}, and its advantage grows with the number of queries, although the few-shot prompt remains the better option when cost is not a concern.

\textbf{Format is the source of variation that remains once a prompt is well-specified.} In Appendix~\ref{app:missing-info}, we compare format with two other sources of prompt variation on the same models and datasets. Missing information, such as a missing label list or answer cue, is by far the largest, with a median spread across the minimal templates of $50.0$ points on MCQA and $28.3$ on classification (against $17.4$ and $16.0$ across formats). However, it is best fixed in the text, by adding the label list and the answer cue. Wording matters least, with a spread of $3.6$ and $9.8$ points across paraphrases. Steering also helps less there, as ShotAlign gains only $1.1$ and $2.1$ points in mean accuracy. As such, \textbf{steering is meant for what the text cannot fix}, i.e., complete prompts in formats the developer does not control.

\section{Transferring the Few-Shot Shift Across Datasets}\label{sec:transfer}

\begin{table}[t]
\centering
\small
\setlength{\tabcolsep}{4pt}
\begin{tabular*}{\columnwidth}{@{\extracolsep{\fill}}lrrrr@{}}
\toprule
 & \multicolumn{2}{c}{\textbf{MCQA}} & \multicolumn{2}{c}{\textbf{Cls}} \\
\cmidrule(lr){2-3}\cmidrule(lr){4-5}
\textbf{Few-shot shift} & \textbf{Mean}$\uparrow$ & \textbf{Worst}$\uparrow$ & \textbf{Mean}$\uparrow$ & \textbf{Worst}$\uparrow$ \\
\midrule
Own (ShotAlign) & +3.9 & +15.7 & +2.9 & +11.0 \\
Same-type datasets & +4.2 & +14.7 & +1.8 & +9.0 \\
Other-type datasets & +1.3 & +5.1 & +2.2 & +11.2 \\
\bottomrule
\end{tabular*}
\caption{Median gain over Base in mean accuracy across formats and on the worst format when transferring the few-shot shift of ShotAlign across datasets. \textbf{The few-shot shift transfers between MCQA datasets and from MCQA to classification, but not from classification to MCQA.}}
\label{tab:transfer}
\end{table}

As the few-shot shift is the same for every format of a template, we investigate \textit{how well it transfers between datasets}. For each target dataset, we replace its few-shot shift with the shift averaged over the other datasets of the same task type (\textbf{same-type datasets}, e.g., the other MCQA datasets for an MCQA target) or of the other task type (\textbf{other-type datasets}). As such, the method needs neither demonstrations nor labelled questions, only the unlabelled questions for the format offset. We evaluate on a subset of 5 models (up to 8B parameters) with all datasets. Table~\ref{tab:transfer} presents the results, and Appendix~\ref{app:transfer} the full results.

\textbf{On MCQA, the few-shot shift transfers between datasets almost without loss.} The shift from the other MCQA datasets gains $4.2$ points in mean accuracy and $14.7$ on the worst format, against $3.9$ and $15.7$ for the target's own shift, and matches or beats it in 15 of the 30 cells. This is in line with the shifts of MCQA datasets being very similar, with a median cosine similarity of $0.87$--$0.94$ per model. On classification, the transfer is not without loss. The transfer from other classification datasets gains only $9.0$ in worst accuracy as compared to $11.0$ when using the same dataset.

\textbf{Between task types, the transfer is asymmetric.} The shift from MCQA datasets keeps most of the gain on classification ($2.2$ and $11.2$ against $2.9$ and $11.0$). In the other direction, the shift from classification datasets gains only $1.3$ and $5.1$ on MCQA. We hypothesise that this is due to the label words, where the shift of a classification dataset also moves the state towards its own labels, which compete with the labels of other tasks. At the same time the shifts of classification datasets are less similar to each other, at $0.63$--$0.75$, while the MCQA shift is not tied to particular option letters and carries mostly the part shared by all tasks. As such, \textbf{the few-shot shift does not have to be built for each dataset, as long as the source datasets do not bring competing label words}.

\section{Additional Ablations of ShotAlign}\label{sec:ablations}
In this section, we analyse which parts and design choices of ShotAlign matter. Specifically, we focus on the parts of the vector, the target, the layer, the strength and model size. The results are in Table~\ref{tab:ablations-main}, with full results in Appendix~\ref{app:ablations}.

\begin{table}[t]
\centering
\small
\setlength{\tabcolsep}{3pt}
\begin{tabularx}{\columnwidth}{@{}X@{}r@{}rr@{}r@{}}
\toprule
& \multicolumn{2}{c}{\textbf{MCQA}} & \multicolumn{2}{c}{\textbf{Cls}} \\
\cmidrule(lr){2-3}\cmidrule(lr){4-5}
\textbf{Variant} & \textbf{Mean}$\uparrow$ & \textbf{Worst}$\uparrow$ & \textbf{Mean}$\uparrow$ & \textbf{Worst}$\uparrow$ \\
\midrule
ShotAlign, full build & +4.2 & +15.6 & +3.4 & +11.7 \\
\midrule
\multicolumn{5}{l}{\emph{Parts of the vector}} \\
\quad Few-shot shift only & +3.4 & +8.9 & +1.8 & +3.8 \\
\quad MeanAlign only & +1.3 & +8.6 & +1.0 & +6.7 \\
\multicolumn{5}{l}{\emph{Target and data}} \\
\quad Target from 1 format & +3.9 & +13.5 & +2.9 & +9.0 \\
\quad Target from 3 formats & +4.1 & +15.0 & +3.0 & +11.3 \\
\quad Other templates' demonstrations & +4.2 & +15.7 & +3.6 & +11.6 \\
\quad 10 unlabelled questions & +3.9 & +15.4 & +3.5 & +11.8 \\
\quad 1 demonstration per class & +4.0 & +15.3 & +4.4 & +12.3 \\
\quad 4 demonstrations per class & +4.0 & +15.0 & +3.4 & +11.3 \\
\quad Random demonstrations & +4.0 & +15.3 & +3.8 & +11.5 \\
\multicolumn{5}{l}{\emph{Layer and strength}} \\
\quad Fixed middle layer & +2.8 & +10.1 & +3.2 & +7.5 \\
\quad Label-free rule & +3.2 & +12.2 & +2.6 & +9.4 \\
\quad 50 dev questions & +3.9 & +14.6 & +3.2 & +11.3 \\
\quad 10 dev questions & +3.5 & +13.2 & +2.8 & +10.2 \\
\quad Sequential, 6 layers & +4.1 & +15.2 & +4.9 & +12.5 \\
\quad Strength 0.5 & +3.1 & +10.7 & +2.9 & +9.0 \\
\quad Strength 1.5 & +3.6 & +14.6 & +1.0 & +5.9 \\
\quad Strength 2 & +2.0 & +10.2 & $-$0.7 & +0.5 \\
\bottomrule
\end{tabularx}
\caption{Median gain of ShotAlign variants in mean accuracy across formats and in worst-format accuracy. \textbf{Both ShotAlign components are needed, while the dependence is mostly on how the target is built and on the layer, and not on how many demonstrations are used or how they are selected.}}
\label{tab:ablations-main}
\end{table}

\textbf{Both the few-shot shift and MeanAlign are needed.} The few-shot shift raises performance for all formats together, but does not reduce the performance spread. As such, it keeps most of the mean gain on MCQA ($3.4$ vs $4.2$), while showing lower worst-format gain ($8.9$ vs $15.6$). On the other hand, MeanAlign alone raises the worst format performance, but has a lower effect on the mean ($1.3$ and $1.0$). Combining both provides both of these benefits and wins in almost every dataset-model combination. This is because format sensitivity is mostly a constant offset: at the selected layer, the part of the variance across formats that is the same for every question accounts for about $92\%$ of it (Appendix~\ref{app:discussion}), so one vector per format suffices.

\textbf{The vector depends on the number of formats the target is built from, while the choice of template or demonstrations has low effect.} Pooling the target over 3 formats costs little (within $0.6$ points as compared to using 20 formats), while using only a single format is consistently underperforming. At the same time, building the target only from other templates' demonstrations changes no cell by more than $0.9$ points. As such, \textbf{the target transfers to formats seen only at test time without much loss in benefits}, given its zero-shot mean. Similarly, with 1 or 4 demonstrations per class, the median worst-format gain stays within $0.6$ points. How the demonstrations are chosen also matters little. Across the original demonstrations and 3 random draws of 2 per class, its worst-format accuracy varies by a median of $0.3$ points on MCQA and $0.8$ on classification, against $1.0$ and $3.9$ points for the few-shot prompt itself. Estimating the zero-shot means from only 10 unlabelled questions per format gives the same gain as from 200 ($15.4$ vs. $15.6$ and $11.8$ vs. $11.7$). However, sequential ShotAlign is more dependent on the target, as using the one from 10 questions gains only $3.8$ on the worst classification format.

\textbf{The layer where the vector is applied matters,} while the best layer differs between models (Appendix~\ref{sec:layer-choice}). A fixed middle layer used across all settings loses about a third of the worst-format gain of a layer chosen on dev. Using 50 dev questions instead of 200 loses only $1.0$ (MCQA) and $0.4$ (classification) points on the worst format, while 10 dev questions lose more, and a label-free rule that uses no dev labels keeps most of the gain. Similarly, the \textbf{vector should be added as is}, as increasing or decreasing the strength reduces the benefit.

\textbf{How well ShotAlign works follows how sensitive the model is to format, while we find no relation with its size} (see Appendix~\ref{app:noise-size} for full results). Per model, the full build removes 53--90\% of the format spread on MCQA and 49--80\% on classification, with the share not being related to size (Spearman $+0.41$ and $-0.07$, not significant), so ShotAlign removes the most where there is the most to remove.

\section{Practical Recommendations}
\label{sec:recommendations}
Based on our findings, we draw multiple recommendations when dealing with prompt format sensitivity. In line with previous work~\citep{pecher2026revisiting,yang2025prompts}, the most important part is to \textbf{write complete prompts with an answer cue, a label list and an output format}. We confirm that missing information is the largest source of variation, larger than format and wording, and that it is fixed better in the text. In addition, it is important to measure the sensitivity using both the mean and the spread over several formats, as the worst-format gain alone favours fixes that only remove the offset, without raising accuracy.

\textbf{What fix is used depends heavily on the budget available.} The few-shot prompt is the strongest fix, but its cost grows with every query, while ShotAlign removes most of the format sensitivity at under twice the zero-shot cost.

Finally, \textbf{when building and using ShotAlign, add the vector as it is and do not tune the demonstrations.} A strength of 1 works best, and ShotAlign hardly changes with which demonstrations are used or how many per class, so a few labelled examples from any source suffice. Without any labelled data for a new dataset, \textbf{the few-shot shift can be reused from other MCQA datasets}, which keeps most of the gain on both MCQA and classification, leaving only the unlabelled questions per format to collect. The effort is better spent on choosing the layer, which needs only about 50 labelled dev questions, and on building the target from several formats.

\section{Conclusion}\label{sec:conclusion}
In this paper, we propose ShotAlign, a training-free method that adds one steering vector per prompt format to move the hidden state of a zero-shot prompt to the few-shot state of its template. Built from a few demonstrations, 10 unlabelled questions per format and 50 dev questions, it cuts the median spread across 20 formats from 17.4 to 3.9 points on multiple-choice QA and from 16.0 to 7.2 on classification over 8 models and 10 datasets, at less than twice the zero-shot cost, although the few-shot prompt still adds more accuracy. In addition, we confirm that missing information is better fixed in the text, also when compared with steering, and find that steering helps less with paraphrases, whose variation is smaller than that of formats and less constant deeper in the model. As format is the source of prompt sensitivity, of the three we compare, that remains once a prompt is complete, and no edit to the text removes it, \textbf{ShotAlign gives most of the robustness of demonstrations, without paying for them in every prompt}.

\section*{Limitations}
The proposed ShotAlign method, as with other steering methods, works with the hidden states of the large language models. As such, it needs open weight models or an inference stack that exposes the residual stream and cannot be used through closed-source models or APIs. At the same time, it assumes that the format of a query is known and about 10 unlabelled questions per format and a few labelled demonstrations per class are available. ShotAlign's layer is selected with dev labels. However, choosing the layer on other templates gives the same result, and a label-free rule loses only part of the gain (Appendix~\ref{sec:layer-choice}). The cheap build also depends on its random draw of questions and formats. Although its medians change by less than 1 point across 3 draws, the gain in a single cell can change by several points, mostly through a different choice of layer.

Although we work with 8 models in the paper, four of them are from the Qwen3 family and the largest one has 32B parameters. In our experiments, we have noticed that some models might not be as suitable for steering. The only model we excluded is Gemma-3-4B, due to its massive activation dimensions, which make additive steering unreliable -- however, this is a problem for all steering methods and not only ShotAlign. Similarly, we focus only on instruction-tuned models, where base models might exhibit different behaviour. However, the choice is intentional as instruction-tuned models are better suited for MCQA and classification tasks. Furthermore, ShotAlign uses a constant shift, so it cannot correct input-dependent errors (TREC, classification paraphrases), where other methods might be more suitable (as discussed in the results; e.g., LTV with enough data does better).

In addition, throughout the experiments, we study single-token label evaluation, while open-ended generation is not covered by our analysis. This might change the results to a certain extent, especially for reasoning models.

Finally, we study sensitivity mainly from FormatSpread-style format changes, and to a certain extent the effect of wording and missing information, in English, with templates we wrote or reused from previous work. Other perturbations that might affect prompt robustness, such as option order, are not covered (for the choice of demonstrations, we only check that ShotAlign hardly depends on it).

\section*{Ethical Considerations}
The experiments in this paper work with publicly available datasets and models, citing the original authors. We do not work with any personally identifiable information or offensive content and perform no crowdsourcing for further data annotation. In addition, we are not aware of any potential ethical harms or negative societal impacts of our work, apart from the ones related to the advancement of the field of machine learning. We follow the license terms for all the models and datasets we use. It is possible that the large language models we use contain biases and potentially offensive or harmful content, which steering towards the few-shot state does not remove. In addition, steering towards the few-shot state may carry over biases of the demonstrations, such as a preference for some labels. Finally, as the highest impact of our study is the CO$_2$ generated as part of our experiments, we publicly release the impact statement and the amount of compute used below.

\paragraph{Impact Statement: CO$_2$ Emissions Related to Experiments} The experiments presented in this paper used significant computational resources, as they require evaluating 8 models on 10 datasets under many prompt formats and templates, for every method, baseline and ablation. Overall, the experiments were conducted using a shared high-performance computing infrastructure, which has a carbon efficiency of 0.432 kgCO$_2$eq/kWh (default value used as the actual efficiency of our hardware was not measured). A cumulative of about 4300 hours of computation was performed on hardware of type A100 SXM4 40GB (TDP of 400W) and about 3800 hours on GH200 (TDP of 700W for its H100 GPU). Total emissions are estimated to be 1890 kgCO$_2$eq of which 0 percent were directly offset. This includes all of the inference with all models, the training of the F2C adapters, all ablations and the preliminary experiments. These estimations were conducted using the \href{https://mlco2.github.io/impact#compute}{Machine Learning Impact calculator} presented in \citet{lacoste2019quantifying}. We tried to reduce the compute resources used as much as possible. For example, we cache the hidden states of the build questions and reuse them across ShotAlign variants and ablations, score the labels from a single forward pass instead of generating the answers, and compare the cost of the methods analytically instead of re-running them for timing.

\bibliography{references}
\appendix
\section{Use of AI Assistants}
\label{app:ai-use}
In this work, we have used AI assistants, specifically Claude by Anthropic, for the following: 1) coding assistance, i.e., implementing and debugging the experiments and analysis scripts, managing computational jobs (submitting, checking their state, etc.) and preparing the repository for reproducibility; 2) help with the analysis, such as aggregating results into a more readable form, preparing tables and figures and schematics for the paper. In addition, we have used the assistants as writing assistance to a certain extent, mainly for shortening and polishing parts of the text, checking for consistency between the text and the results and in the paper itself, or to prepare implementation (and other) details in the appendices. We have also utilised them to search for any previous paper we might have missed in our literature search. The research questions, method, design of experiments, interpretation of the results and the majority of the text were produced by the authors. All code, results and text produced with the assistance of AI assistants were reviewed and verified by the authors, and we take full responsibility for the correctness of the methods, results and writing. Finally, we have also used a grammar checker (Grammarly), which might use AI as well.
 
\section{Prompts and Formats}\label{app:prompts}
\newsavebox{\appAbox}

\subsection{Instruction and Minimal Templates}\label{app:templates}
In this Appendix, we present the templates used in our experiments. Each dataset has 20 complete instruction templates and 20 minimal templates. A complete template consists of three parts -- a task description, the output format with the list of labels (option letters for MCQA, label words for classification), and an answer cue (``Answer:'' for MCQA and MNLI, and ``Sentiment:'', ``Emotion:'' or ``Topic:'' for the other classification datasets). The input is laid out in fields, e.g., ``Question:'' and ``Option A:'' to ``Option E:'' for CommonsenseQA. A minimal template keeps the input but omits some of this information. On MCQA, 4 of the 20 minimal templates have a short preamble and no answer cue, 4 have a preamble and the cue ``Answer:'', and 12 end in a continuation phrase, while none of them gives the output format or the label list. On classification, the minimal templates end in a continuation phrase (on MNLI, a yes/no question about the hypothesis). Figure~\ref{fig:template-examples} shows a complete instruction template for CommonsenseQA and TREC, filled with a question from the data. The other MCQA datasets use the CommonsenseQA templates, with the option letters and the number of options adapted. In addition, the TREC and MNLI templates are written in the style of the SST-2 and ISEAR ones, and all templates 10--19 were written for this paper. We use templates 0--9 to build the vectors and select the configurations, while templates 10--19 are held out.

\begin{figure*}[t]
\centering
\begin{minipage}[t]{0.49\textwidth}
\textbf{(a) CommonsenseQA, instruction template 10}\\[2pt]
\begin{lrbox}{\appAbox}\begin{minipage}{0.95\textwidth}\footnotesize
\begin{verbatim}
Answer the multiple-choice question below. Reply
    with only the letter of the correct option (A,
    B, C, D, or E).
Question: Where can books be read?
Option A: cabinet
Option B: backpack
Option C: table
Option D: shelf
Option E: sink

Answer:
\end{verbatim}
\end{minipage}\end{lrbox}\fbox{\usebox{\appAbox}}
\end{minipage}\hfill
\begin{minipage}[t]{0.49\textwidth}
\textbf{(b) TREC, instruction template 10}\\[2pt]
\begin{lrbox}{\appAbox}\begin{minipage}{0.95\textwidth}\footnotesize
\begin{verbatim}
Read the question and label its topic as one of:
    abbreviation; entity; description; person;
    location; number. Answer with one of these
    options only.
Question: What is TMJ ?
Topic:
\end{verbatim}
\end{minipage}\end{lrbox}\fbox{\usebox{\appAbox}}
\end{minipage}
\caption{A complete instruction template for an MCQA dataset (CommonsenseQA, gold answer C) and for a classification dataset (TREC, gold label \emph{abbreviation}), zero-shot. Long lines are wrapped for display, with wrapped continuations indented by four spaces (no prompt line starts with a space).}
\label{fig:template-examples}
\end{figure*}

\subsection{Paraphrases}\label{app:paraphrase-templates}
The 20 instruction templates of a dataset are paraphrases of one complete instruction. As such, they differ only in the wording of the task description, and keep the label list, the field names and the answer cue. Below, we show three of the 20 TREC instructions, each followed by the same lines ``Question: \ldots'' and ``Topic:''.

\begin{itemize}
\item (0) Determine the topic of the question using following options: abbreviation; entity; description; person; location; number. Use only these options.
\item (12) What is the topic of the question? Choose from: abbreviation; entity; description; person; location; number. Use only one of these words.
\item (14) You are a question classifier. For the given question, output one of the following topics: abbreviation; entity; description; person; location; number.
\end{itemize}

\subsection{FormatSpread Formats}\label{app:formatspread}
The format variants follow the grammar of FormatSpread \citep{sclar2024quantifying} -- the wording of a template is kept and only meaning-preserving formatting changes are applied. A variant is one choice for each of the following dimensions:

\begin{itemize}
\item \textbf{Casing} of the field names and the answer cue (``Question'', ``Answer'', ``Topic''): original, lower or upper case. The task description is not changed, and the option letters stay upper case, so that the scored label tokens are the same.
\item \textbf{Separator} after a field name: \texttt{:\textvisiblespace{}}, \texttt{\textvisiblespace{}:\textvisiblespace{}}, \texttt{::\textvisiblespace{}}, \texttt{\textvisiblespace{}-\textvisiblespace{}}, \texttt{\textvisiblespace{}-{}-\textvisiblespace{}} or \texttt{\textvisiblespace{}||\textvisiblespace{}}. Every separator ends with a space, as in the original templates, so the label is scored in the same position.
\item \textbf{Spacing} between the task description and the fields, and between fields: a newline, two newlines, a space, \texttt{\textvisiblespace{}||\textvisiblespace{}} or \texttt{\textvisiblespace{}|\textvisiblespace{}}.
\item \textbf{Option enumeration} (MCQA): \texttt{Option\textvisiblespace{}A:\textvisiblespace{}}, \texttt{A.\textvisiblespace{}}, \texttt{(A)\textvisiblespace{}}, \texttt{A)\textvisiblespace{}}, \texttt{{[}A{]}\textvisiblespace{}}, \texttt{A:\textvisiblespace{}}, \texttt{Option\textvisiblespace{}(A)\textvisiblespace{}} or \texttt{A\textvisiblespace{}-\textvisiblespace{}}.
\item \textbf{Option separator} (MCQA): a newline, a space, \texttt{;\textvisiblespace{}}, \texttt{\textvisiblespace{}|\textvisiblespace{}} or two newlines.
\item \textbf{Label-list separator} (classification, where the instruction lists the labels as ``a; b; c''): \texttt{;\textvisiblespace{}}, \texttt{,\textvisiblespace{}}, \texttt{\textvisiblespace{}|\textvisiblespace{}} or \texttt{\textvisiblespace{}/\textvisiblespace{}}. Here \textvisiblespace{} marks a space.
\end{itemize}

This gives 3600 combinations for an MCQA template, 360 for a classification template with a label list, and 90 for one without it (two SST-2 templates write ``negative or positive''). For each template, variant 0 is the original rendering, and variants 1--19 are 19 distinct combinations drawn at random without replacement (seed 0 plus the template's position in the list of base templates). The few-shot prompt of a variant formats its demonstrations in the same way. Figure~\ref{fig:format-examples} shows four of the 20 variants of one template.

In the format experiments, we use four held-out instruction templates per dataset (10, 12, 15 and 17), each rendered in 20 variants, which gives 80 formats per cell. All vectors for these formats (the zero-shot means and the few-shot target of ShotAlign, as well as the vectors of the steering baselines) are built from the build questions (all 200 in the full build, 10 per format in the cheap build). The layers and hyperparameters are selected on the 200 dev questions (50 in the cheap build), and all reported numbers are on the test questions. The two steering baselines that are built from templates rather than formats, i.e., the Instruction Vector and I2CL, use the build templates 0--9 (instruction and minimal).

\begin{figure*}[t]
\centering
\begin{minipage}{\textwidth}
\textbf{(a) Variant 0 (original):} original case, \texttt{:\textvisiblespace{}}, newline, \texttt{Option\textvisiblespace{}A:\textvisiblespace{}}, newline\\[2pt]
\begin{lrbox}{\appAbox}\begin{minipage}{0.98\textwidth}\footnotesize
\begin{verbatim}
Answer the multiple-choice question below. Reply with only the letter of the correct option (A, B,
    C, D, or E).
Question: Where can books be read?
Option A: cabinet
Option B: backpack
Option C: table
Option D: shelf
Option E: sink

Answer:
\end{verbatim}
\end{minipage}\end{lrbox}\fbox{\usebox{\appAbox}}

\vspace{4pt}
\textbf{(b) Variant 2:} lower case, \texttt{\textvisiblespace{}:\textvisiblespace{}}, space, \texttt{A)\textvisiblespace{}}, \texttt{;\textvisiblespace{}}\\[2pt]
\begin{lrbox}{\appAbox}\begin{minipage}{0.98\textwidth}\footnotesize
\begin{verbatim}
Answer the multiple-choice question below. Reply with only the letter of the correct option (A, B,
    C, D, or E). question : Where can books be read? A) cabinet; B) backpack; C) table; D) shelf;
    E) sink answer :
\end{verbatim}
\end{minipage}\end{lrbox}\fbox{\usebox{\appAbox}}

\vspace{4pt}
\textbf{(c) Variant 10:} upper case, \texttt{::\textvisiblespace{}}, newline, \texttt{(A)\textvisiblespace{}}, space\\[2pt]
\begin{lrbox}{\appAbox}\begin{minipage}{0.98\textwidth}\footnotesize
\begin{verbatim}
Answer the multiple-choice question below. Reply with only the letter of the correct option (A, B,
    C, D, or E).
QUESTION:: Where can books be read?
(A) cabinet (B) backpack (C) table (D) shelf (E) sink

ANSWER::
\end{verbatim}
\end{minipage}\end{lrbox}\fbox{\usebox{\appAbox}}

\vspace{4pt}
\textbf{(d) Variant 17:} upper case, \texttt{:\textvisiblespace{}}, \texttt{\textvisiblespace{}||\textvisiblespace{}}, \texttt{Option\textvisiblespace{}A:\textvisiblespace{}}, \texttt{;\textvisiblespace{}}\\[2pt]
\begin{lrbox}{\appAbox}\begin{minipage}{0.98\textwidth}\footnotesize
\begin{verbatim}
Answer the multiple-choice question below. Reply with only the letter of the correct option (A, B,
    C, D, or E). || QUESTION: Where can books be read? || Option A: cabinet; Option B: backpack;
    Option C: table; Option D: shelf; Option E: sink || ANSWER:
\end{verbatim}
\end{minipage}\end{lrbox}\fbox{\usebox{\appAbox}}
\end{minipage}
\caption{Four of the 20 FormatSpread variants of CommonsenseQA instruction template 10 on the same question (the bold line lists the casing, separator, spacing, option enumeration and option separator). Long lines are wrapped for display, with indented continuations, and each template ends with a space after the cue (dropped at inference, Appendix~\ref{app:implementation}).}
\label{fig:format-examples}
\end{figure*}

\subsection{The Few-Shot Prompt}\label{app:few-shot}
We sample the demonstrations once per dataset, two per class, and use the same demonstrations, in the same order, for every question, template and format. As such, the number of demonstrations is 10 for CommonsenseQA and MMLU-Pro (one per letter for MMLU-Pro), 8 for MMLU, ARC-Challenge and OpenBookQA, 4 for PIQA and SST-2, 14 for ISEAR, 12 for TREC and 6 for MNLI. The demonstrations come from a split that is not evaluated -- the MMLU validation split, the remaining MMLU-Pro test questions of the same categories, and the training split for the other datasets (for TREC, without the training questions that also occur in the test set). They are sampled per class with a fixed seed (\texttt{random\_state=42}) and then shuffled with a fixed seed (0 for MCQA, 42 for classification). Each demonstration consists of the template's input fields followed by the cue and the gold label, in the same template and format as the query. For an instruction template, the task description appears once at the top, followed by the demonstrations and then the query (with blank lines between MCQA demonstrations and one newline between classification demonstrations). For a minimal template, each demonstration is the filled template followed by its label, and the query comes last.

All templates, formats and paraphrases for all datasets, and the scripts that generate them, are in the repository (\repourl).

\section{Implementation Details}
\label{app:implementation}

In this Appendix, we present the implementation details of all methods. All methods share one split per dataset (200 build, 200 dev and the rest test). All methods use the same prompt templates and formats as ShotAlign, with small modifications required by some of the methods (e.g., content-free inputs for contextual calibration, permuted options for PriDe, or the prepended instruction line for the Instruction Vector), which we describe below. In the format experiments, we choose the hyperparameter of a method on dev in the cell's 80 formats, by the worst-format accuracy averaged over the 4 templates and without a guard (F2C by dev F1, as in its original setup). Only ZeroAlign uses a guard. Tables~\ref{tab:builds} and~\ref{tab:baseline-hparams} summarise the builds of ShotAlign and the settings of the other methods. In addition, Algorithms~\ref{alg:shotalign} and~\ref{alg:sequential} give the pseudocode of one-layer and sequential ShotAlign, where $h^{l}(\cdot)$ is the residual-stream state at the output of block $l$ and the last prompt token.

\paragraph{Datasets.} Table~\ref{tab:datasets} lists the source of each dataset, its size and its labels. We split every dataset once, with a fixed random permutation (seed 0), into 200 build, 200 dev and the remaining test questions, and use the same split for all models and methods. The demonstrations are sampled from data outside this split (Appendix~\ref{app:few-shot}).

\begin{table*}[t]
\centering
\footnotesize
\begin{tabularx}{\textwidth}{lXrr>{\raggedright\arraybackslash}p{0.25\textwidth}}
\toprule
\textbf{Dataset} & \textbf{Source of the questions} & \textbf{Total} & \textbf{Test} & \textbf{Labels} \\
\midrule
CommonsenseQA & validation split & 1221 & 821 & A--E \\
MMLU & 2000 test questions sampled from 28 subjects without mathematics & 2000 & 1600 & A--D \\
MMLU-Pro & 2000 test questions with 10 options sampled from the questions taken from MMLU (not in our MMLU sample), in the categories biology, business, computer science, economics, health, history, law, philosophy, psychology and other & 2000 & 1600 & A--J \\
ARC-Challenge & test questions with the options A--D & 1144 & 744 & A--D \\
OpenBookQA & test and validation splits, topped up with 1000 train questions & 2000 & 1600 & A--D \\
PIQA & validation split (the test labels are not public) & 1838 & 1438 & A, B \\
\midrule
SST-2 & GLUE validation split, topped up with 1128 sentences of the original test set & 2000 & 1600 & negative, positive \\
ISEAR & test split & 1879 & 1479 & shame, joy, sadness, disgust, anger, fear, guilt \\
TREC & test split (coarse classes), topped up with 1500 train questions & 2000 & 1600 & abbreviation, entity, description, person, location, number \\
MNLI & 2000 questions sampled from the matched validation split & 2000 & 1600 & yes, unclear, no \\
\bottomrule
\end{tabularx}
\caption{Datasets: source of the questions, number of questions (Total, of which 200 build and 200 dev) and the test questions, and the label words. The MNLI labels yes, unclear and no stand for entailment, neutral and contradiction, as ``entailment'' is not a single token. \textbf{Every cell is evaluated on at least 744 test questions per format.}}
\label{tab:datasets}
\end{table*}

\begin{algorithm}[t]
\caption{One-layer ShotAlign for a template $t$ with formats $F(t)$. Full build: $Q_0 = Q_1$ are all 200 build questions, $G = F(t)$, and the layer is chosen on the full dev split. Cheap build: $Q_0$ and $Q_1$ are two independent draws of 10 random build questions, $G$ is 3 random formats of $t$, and the layer is chosen on 50 dev questions $\times$ 5 formats per template.}
\label{alg:shotalign}
\begin{algorithmic}[1]
\Require model; formats $F(t)$; target formats $G \subseteq F(t)$; demonstrations $D$ (two per class); unlabelled build questions $Q_0$ (zero-shot means) and $Q_1$ (target); layer grid $\Lambda$ (6 layers); labelled dev questions
\Statex \textbf{Build}
\For{each layer $l \in \Lambda$}
  \State $\tau_t^{l} \gets$ mean of $h^{l}(\textsc{FewShot}(g,D,q))$ over $g \in G$, $q \in Q_1$ (shared few-shot target)
  \For{each format $f \in F(t)$}
    \State $\mu_f^{l} \gets$ mean of $h^{l}(\textsc{ZeroShot}(f,q))$ over $q \in Q_0$ (zero-shot mean, no labels)
    \State $v_f^{l} \gets \tau_t^{l} - \mu_f^{l}$
  \EndFor
\EndFor
\Statex \textbf{Layer choice}
\State $L \gets \arg\max_{l \in \Lambda}$ dev accuracy on the worst format, averaged over templates, with $v_f^{l}$ added at layer $l$
\Statex \textbf{Inference} for a query $x$ in format $f$
\State run $\textsc{ZeroShot}(f, x)$, adding $v_f^{L}$ to the residual stream at layer $L$ and the last prompt position only
\State \Return the label with the highest log-probability at the last position
\end{algorithmic}
\end{algorithm}

\begin{algorithm}[t]
\caption{Sequential ShotAlign. The target is the unsteered few-shot state at every layer, and only the zero-shot means are re-estimated with the earlier shifts applied. $Q_1$ is 200 build questions in all formats of $t$, and $Q_0$ is 100 build questions per format.}
\label{alg:sequential}
\begin{algorithmic}[1]
\Require as in Algorithm~\ref{alg:shotalign}, without dev questions; grid layers $l_1 < \dots < l_6$
\For{$k = 1, \dots, 6$} \Comment{shallow to deep}
  \State $\tau_t^{l_k} \gets$ mean of $h^{l_k}\big(\textsc{FewShot}(g, D, q)\big)$ over $g \in G$, $q \in Q_1$ \Comment{unsteered}
  \For{each format $f \in F(t)$}
    \State $\mu_f^{l_k} \gets$ mean of $h^{l_k}\big(\textsc{ZeroShot}(f, q)\big)$ over $q \in Q_0$, with $v_f^{l_1}, \dots, v_f^{l_{k-1}}$ added at their layers
    \State $v_f^{l_k} \gets \tau_t^{l_k} - \mu_f^{l_k}$
  \EndFor
\EndFor
\Statex \textbf{Inference} for a query $x$ in format $f$: run $\textsc{ZeroShot}(f, x)$, adding $v_f^{l_k}$ at every layer $l_k$ and the last prompt position
\end{algorithmic}
\end{algorithm}

\begin{table*}[t]
\centering
\footnotesize
\begin{tabularx}{\textwidth}{X*{4}{>{\centering\arraybackslash}X}}
\toprule
\textbf{Build} & \textbf{$|Q|$ per format} & \textbf{Target: $|G|$ formats $\times$ questions} & \textbf{Layer} & \textbf{Draws}  \\
\midrule
One-layer, full build & 200 & 20 $\times$ 200 & dev: 200 q.\ $\times$ 80 formats & 1  \\
One-layer, cheap build & 10 & 3 $\times$ 10 & dev: 50 q.\ $\times$ 20 formats & 3 (seed 0 reported)  \\
One-layer, data budget & $N$ & 20 $\times$ $N$ (same questions) & full build's & 1  \\
One-layer, target from $m$ formats & 200 & $m \times 200$, $m \in \{1,3,5\}$ & full build's & 3  \\
Sequential, as run & 100 & 20 $\times$ 200 & all 6 grid layers & 1  \\
Sequential, cheap / target sweep & 10 & 3 $\times$ $\{10, 25, 50, 100\}$ & all 6 grid layers & 3  \\
\bottomrule
\end{tabularx}
\caption{Builds of ShotAlign. $Q$ represents unlabelled build questions for each zero-shot mean $\mu_f$; target is the formats $G$ of the template whose few-shot prompts are pooled, times the build questions they are run on. With a target from $m$ formats, each steered format pools the few-shot prompts of $m$ random other formats of its template.}
\label{tab:builds}
\end{table*}

\paragraph{ShotAlign.} $h$ is the residual stream at the output of decoder block $L$ (0-indexed) at the last prompt token. The vector $v_f$ is added to the same tensor, at the last prompt position only, with the strength fixed at 1. In the full build, $\mu_f$ averages all 200 build questions, and $\tau_t$ averages the few-shot prompts of the same questions in all 20 formats of the template. One-layer ShotAlign selects its layer from a grid of six layers, which consists of $\{8, 12, 16, 20, 24, 28\}$ in a 32-layer model. For models with fewer than 32 layers, we scale it by depth$/32$, and for models with more than 36 layers by depth$/36$, which is the relative depth used for the 36-layer Qwen3 models (rounded to the nearest layer). See Table~\ref{tab:layer-grids} for the full list of layers for each model. The sequential ShotAlign steers all 6 layers. The cheap build takes $\tau_t$ from 3 random formats per template $\times$ 10 random build questions, and $\mu_f$ from a second, independent draw of 10 random build questions, the same for every format (0.13M tokens per cell in the median). We run it end to end with its own layer choice. The vectors are built at all 6 grid layers from the same draws, the layer with the best worst-format accuracy is chosen on 50 random dev questions $\times$ 5 random formats per template (averaged over the 4 templates, 6000 forward passes, about 0.46M tokens), and the test split is evaluated in all 80 formats at that layer. We repeat the cheap build with 3 independent draws of these questions and formats (seeds 0--2), and the main results report seed 0. \emph{Sequential ShotAlign} applies the shift at the 6 grid layers from shallow to deep, re-estimating $\mu_f$ at each layer with the earlier shifts applied, while the target stays the unsteered few-shot state. Its cheap runs (seeds 0--2) reuse the draws of the one-layer cheap run with the same seed. \emph{MeanAlign} replaces $\tau_t$ by the mean of $\mu_g$ over the formats of the template and selects its own layer in the same way. The \emph{few-shot shifts} of Table~\ref{tab:vector-parts} average the few-shot minus zero-shot means over the formats of a template or over all 80 formats, at ShotAlign's layer.

\begin{table}[t]
\centering
\small
\begin{tabular}{lrl}
\toprule
\textbf{Model} & \textbf{Layers} & \textbf{Grid} \\
\midrule
Llama-3.2-3B & 28 & 7, 10, 14, 18, 21, 24 \\
Qwen3-4B & 36 & 8, 12, 16, 20, 24, 28 \\
Llama-3.1-8B & 32 & 8, 12, 16, 20, 24, 28 \\
Qwen3-8B & 36 & 8, 12, 16, 20, 24, 28 \\
Ministral-3-8B & 34 & 8, 12, 16, 20, 24, 28 \\
Gemma-3-12B & 48 & 11, 16, 21, 27, 32, 37 \\
Qwen3-14B & 40 & 9, 13, 18, 22, 27, 31 \\
Qwen3-32B & 64 & 14, 21, 28, 36, 43, 50 \\
\bottomrule
\end{tabular}
\caption{Number of decoder layers and the six grid layers used for layer selection and for sequential ShotAlign (decoder layers are counted from 0, and the vector is added to the layer's output).}
\label{tab:layer-grids}
\end{table}

\paragraph{Controls.} The random control of a format is a Gaussian direction with the per-layer norm of $v_f$, applied at the selected layer. The label-shift control adds to the unsteered label log-softmax scores the mean change that ShotAlign causes in them on the test batch, per format.

\begin{table*}[t]
\centering
\footnotesize
\begin{tabularx}{\textwidth}{lXXX}
\toprule
\textbf{Method} & \textbf{Data} & \textbf{Searched} & \textbf{Selection} \\
\midrule
Batch Calibration & test batch per format; variants: 1, 8, 32 or 200 build q. & -- & -- \\
Contextual calibration & 3 content-free inputs per format & -- & -- \\
PriDe (MCQA) & 20 build q.\ $\times$ all cyclic option permutations, per format & -- & -- \\
Instruction Vector & 200 build q.\ $\times$ 10 build minimal templates & 7 layers & first 100 dev q., build minimal templates \\
I2CL & 5 labelled build q.\ per class $\times$ 20 build templates & none (original defaults) & -- \\
LTV & 200 build q.\ per format (zero- and few-shot) & $\lambda \in \{0.5, 5, \dots, 5{\times}10^5\}$, 7 values & dev \\
kNN / cluster shift & as LTV; $N$ build q.\ per format & $k \in \{1,3,5,10,25,50\}$; $C \in \{2,3,4,6,8,12\}$ & dev \\
F2C & 200 unlabelled build q.\ $\times$ 80 formats & checkpoint, every 5 steps & dev F1 (uses labels) \\
Ensembles & 5 or 20 formats of the template & -- & -- \\
\bottomrule
\end{tabularx}
\caption{Data and hyperparameters of the baselines in the format experiments (q.\ = questions; dev = 200 dev questions in the 80 formats unless stated).}
\label{tab:baseline-hparams}
\end{table*}

\paragraph{Calibration.} \emph{Contextual calibration} \citep{zhao2021calibrate} runs each format on ``N/A'', the empty string and ``[MASK]'' in place of the question and every option (or the sentence, premise and hypothesis), averages the class-normalised label probabilities over the three, and predicts $\arg\max_c [\log p(c \mid x) - \log p_{\mathrm{cf}}(c)]$. \emph{Batch Calibration} \citep{zhou2024batch} subtracts the mean label score of each format over the batch. In Table~\ref{tab:main-results}, the batch is the whole test split of the format (744--1600 questions). We average log-probabilities, whereas the original averages probabilities. To check that using the test batch does not favour Batch Calibration, we also estimate its correction from 1, 8, 32 or 200 build questions. \emph{PriDe} \citep{zheng2024large} estimates the prior of each format over option letters from the first 20 build questions, each with all cyclic permutations of its options, and subtracts the log prior from the class-normalised test log-probabilities. We average the per-question priors in log space, whereas the original averages them as probabilities, and the original estimates the prior on part of the test questions.

\paragraph{Instruction Vector} \citep{stolfo2025improving}. The pairs are a minimal prompt with and without one prepended instruction line (the task description of the first build instruction template), over the build minimal templates and questions (2000 pairs). As published, $u_l$ is the normalised mean difference at the last token, injected at one layer and at all positions, including the generated ones, as $h \leftarrow h + (z - h \cdot u)\,u$, with $z$ the mean projection of the instructed states on $u_l$. The layer is used only if it beats the unsteered model on dev. The original steers explicit output instructions (e.g., format or length). Here, the instruction is the task description, and we select the layer on minimal templates and then apply it unchanged to the 80 formats. In total, 75 of the 80 cells have a selected layer (47 MCQA, 28 classification). In the other 5 (Gemma-3-12B on MMLU-Pro and TREC, Llama-3.2-3B on TREC, Qwen3-32B on SST-2 and TREC), the method falls back to the unsteered prompt.

\paragraph{I2CL} \citep{li2025implicit}. Five labelled build questions per class, each rendered with its label in all 20 build templates, give the context vectors, i.e., the mean attention and MLP outputs at the last token, per layer. At every layer and position, $a \leftarrow \lambda_a a_{\mathrm{ctx}} + \beta_a a$, and likewise for the MLP. The $4L$ coefficients (initialised at $\lambda = 0.1$, $\beta = 1$) are fitted with the label cross-entropy on the same demonstrations, each time in a random build template, using AdamW, a learning rate of $10^{-2}$ with cosine decay to $10^{-5}$, 100 epochs, 4 demonstrations per step and residual noise of $0.001 \lVert r \rVert$. These are the original defaults, which we did not tune. We make the following changes: one vector for all formats, the noise added at the output of each layer rather than after each sub-block, and one demonstration per forward pass with gradient accumulation, because padded batches gave NaN coefficients in 41 of 50 cells of a first fit (all refitted).

\paragraph{LTV} \citep{kwon2026distributional}. For each format, we fit a ridge map without bias from the final-layer (post-norm) last-token zero-shot state $h_{\mathrm{zs}}$ to $h_{\mathrm{icl}} - h_{\mathrm{zs}}$ over the 200 build questions, where $h_{\mathrm{icl}}$ uses the format's own few-shot prompt. The logits are computed from $h_{\mathrm{zs}} + W h_{\mathrm{zs}}$. The dev choice of $\lambda$ (ties broken towards the larger) is 500 in 29 of 80 cells, 50 in 16, 5000 in 15, 5 in 13 and another value in 7. The original uses 30 demonstrations, 256 queries and $\lambda = 5$. Low-data LTV refits on $N \in \{10, 25, 50, 100\}$ build questions per format (3 subsets), with $\lambda$ reselected. The \emph{nearest-neighbour shift} uses LTV's cached states. The shift of build question $q$ in format $f$ is the pooled few-shot state of $q$ minus its zero-shot state in $f$, and a test state receives the mean shift of its $k$ nearest build questions (cosine, centred states) or of its $k$-means cluster.

\paragraph{F2C} \citep{hejabi2026flip}. We ported the objective and training setup from the authors' code (their study 1). A LoRA adapter (rank 16, $\alpha$ 32, dropout 0.05, on the q, k, v, o, gate, up and down projections of every decoder block) is trained without labels on the 200 build questions in all 80 formats. We use AdamW, a learning rate of $10^{-5}$, weight decay of 0.01, a cosine schedule, 32 questions per step (each in all 80 formats), at most 150 steps, seed 42, and early stopping on the unsupervised dev loss (patience of 5 evaluations after 20 steps, with 76 of 80 cells stopped at steps 40--145). Their loss weights are set per dataset and none of our datasets is among them, so we use the per-parameter median of their 12 settings (consensus weight 1.0, $\tau = 1.3$, top-$k$ 3, weights 0.03--0.15, temperature 2.0, $\beta_{\mathrm{JSD}} = 0.1$). Table~\ref{tab:main-results} uses their checkpoint choice, i.e., the best dev F1 (steps 5--115, median 45). In addition, we make the following changes to fit our setting: the same templates and formats as ShotAlign, our single-token label scoring, a bf16 model with fp32 adapters, and eager attention in the training pass, because SDPA gave NaN gradients with left padding.

\paragraph{Ensembles and the few-shot prompt.} The 5-format ensemble averages the label log-softmax scores of a format and 4 other formats of its template, drawn once at random, and the 20-format ensemble uses all formats. The few-shot prompt uses the demonstrations of Appendix~\ref{app:few-shot}, rendered in the format of the query. ShotAlign's target and LTV use the same prompts.

\paragraph{Label scoring and generation.} Inference is in bf16. Prompts are raw text with the BOS token and without a trailing space, so that a label is scored as the token `` X'' that follows ``Answer:''. The prediction is the argmax over classes of the label log-probability at the last prompt position (softmax over the vocabulary), with MCQA letters scored as the better of ``X'' and `` X'' and classification words as the single token `` word''. For each model, we check that each scored form is one token, that no two classes share one, and that it is the token the tokeniser produces after each kind of prompt ending. Generation is greedy with 10 new tokens. A rule-based parser takes the label the answer starts with or the first explicit answer statement (for word labels, the first label or listed synonym mentioned, and for MNLI only the leading word or an explicit statement), and an answer that lists several labels or none counts as wrong.

\section{Cost}\label{app:cost}
\begin{figure*}[t]
\centering
\includegraphics[width=0.85\textwidth]{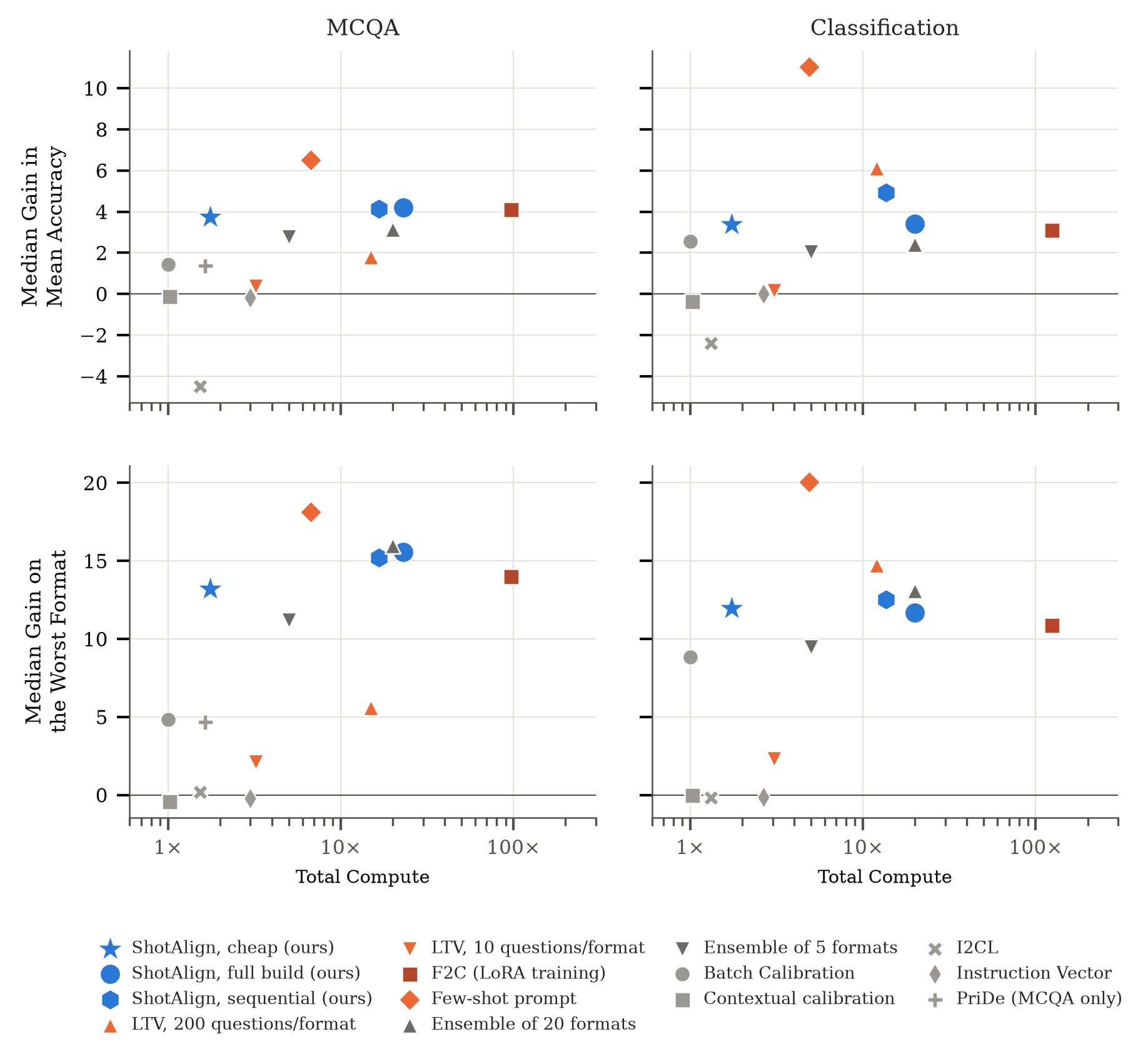}
\caption{Median gain in mean accuracy across formats (top) and on the worst format (bottom) against total compute: tokens processed to build the method once per model and dataset and to answer 10000 queries, as a multiple of answering them zero-shot (training tokens count three times). ShotAlign, cheap: 10 unlabelled questions per format, the target from 3 formats, the layer chosen on 50 dev questions in 20 formats. Medians over all 80 cells (48 MCQA, 32 classification), as in Table~\ref{tab:main-results}. LTV is also shown when built from 10 questions per format (78 cells with these runs, while Table~\ref{tab:ltv-lowdata} refits LTV on cached states in all 80), and PriDe applies only to MCQA.}
\label{fig:cost-mean}
\end{figure*}

In this Appendix, we describe how we calculate the cost of each method compared in Section~\ref{sec:cost}. The resulting compute of each method is given in Table~\ref{tab:cost}. We also present the performance-cost trade-off between the methods in Figure~\ref{fig:cost-mean}.

\paragraph{Measure of cost.} We measure cost as the number of tokens processed by forward passes, which is proportional to compute (about $2 \times$ parameters FLOPs per token, as attention over our short prompts is negligible). A token used in training counts three times (forward and backward pass). For each method, we count 1) the \textit{build cost}, paid once per model and dataset, and 2) the \textit{per-query cost} of answering one question. The total cost is the build cost plus the per-query cost of 10000 queries, given as a multiple of answering the same 10000 queries zero-shot. As such, a method without a build step and with the zero-shot prompt per query costs $1\times$. The prompt lengths are measured with each model's tokeniser on 40 random questions in 20 of the 80 formats of the held-out templates, separately for the zero-shot prompt ($z$, a median of 85 tokens), the few-shot prompt ($I$) and the build templates of the Instruction Vector and I2CL ($z_m$ for the minimal and $z_i$ for the instruction templates). The pass counts follow the runs as we performed them, with $F = 80$ formats, $B = 200$ build and $D = 200$ dev questions. A method that builds one vector or prior per model and dataset has the per-query cost of the zero-shot prompt, as the vector or prior is applied within the same forward pass.

\begin{table*}[t]
\centering
\small
\begin{tabularx}{\textwidth}{X*{3}{>{\centering\arraybackslash}p{0.14\textwidth}}}
\toprule
\textbf{Method} & \textbf{Build, once per model $\times$ dataset (tokens)} & \textbf{Per query (tokens)} & \textbf{Total for 10k queries ($\times$ zero-shot)} \\
\midrule
Zero-shot / Batch Calibration & 0 & 85 & 1.0 \\
Contextual calibration & 0.02M & 85 & 1.0 \\
I2CL (one vector from the build templates) & 0.2--0.5M & 85 & 1.3--1.5 \\
PriDe (MCQA only; prior from 20 build questions $\times$ all cyclic permutations per format) & 0.6M & 85 & 1.6 \\
ShotAlign, cheap (10 questions per format, layer on 50 dev questions $\times$ 20 formats) & 0.5--0.7M & 85 & 1.7--1.8 \\
Instruction Vector (one vector, layer sweep on dev) & 1.1--2.0M & 85 & 2.7--3.0 \\
Few-shot prompt & 0 & 505 & 4.9--6.7 \\
Ensemble, 5 formats & 0 & 423 & 5.0 \\
LTV, 200 questions per format & 7--12M & 85 & 12--15 \\
ShotAlign, sequential (target from 200 questions in 80 formats, 100 questions per format, no layer selection) & 8--14M & 85 & 14--17 \\
ShotAlign, full (200 questions, layer on the full dev split) & 13--19M & 85 & 20--23 \\
Ensemble, 20 formats & 0 & 1692 & 20 \\
F2C (LoRA training; 3.3 GPU-h) & 74--95M & 85 & 97--124 \\
\bottomrule
\end{tabularx}
\caption{Compute of each method, measured as the tokens processed to build it once per model and dataset, per query, and in total for 10000 queries as a multiple of zero-shot answering. Ranges give the medians over classification and over MCQA cells (lower value first), and per-query tokens are medians over all cells. Tokens processed count every forward pass (training tokens three times, for the backward pass), and FLOPs are about 2 $\times$ parameters $\times$ tokens. The cheap build of ShotAlign costs less than twice zero-shot answering.}
\label{tab:cost}
\end{table*}

\paragraph{Build cost of each method.} The build cost is computed as follows:
\begin{itemize}
\item \textbf{ShotAlign, full build:} $B \times F$ zero-shot passes for the means $\mu_f$ and $B \times F$ few-shot passes for the target (one pass gives the states at every layer), and $6 \times D \times F$ zero-shot passes on dev to choose the layer.
\item \textbf{ShotAlign, cheap build:} $10 \times F$ zero-shot passes for the means and $10 \times 3$ formats $\times$ 4 templates few-shot passes for the target, and $6 \times 50$ dev questions $\times$ 20 formats zero-shot passes to choose the layer. Without the layer choice, the build needs about 0.13M tokens per model and dataset.
\item \textbf{ShotAlign, sequential:} $B \times F$ few-shot passes for the target and, at each of the 6 grid layers, $100 \times F$ zero-shot passes to re-estimate the means with the earlier shifts applied. No layer is chosen.
\item \textbf{LTV:} $N \times F$ zero-shot and $N \times F$ few-shot passes to fit the maps ($N = 200$ in Table~\ref{tab:main-results}), and $D \times F$ zero-shot passes on dev to choose $\lambda$ from the cached states.
\item \textbf{F2C:} each training step processes one question in all $F$ formats with a pass without gradients and a training pass (4 forward-equivalent passes per token), and the dev set ($D \times F$) is evaluated every 5 steps. The numbers of steps and evaluations are taken from the training logs.
\item \textbf{I2CL:} the context vector is extracted from 5 demonstrations per class rendered in the 20 build templates, and its coefficients are calibrated for 100 epochs over the $5 \times C$ demonstrations ($C$ classes), with a forward and a backward pass through the frozen model.
\item \textbf{Instruction Vector:} $2 \times B \times 10$ passes over the build templates with and without the instruction, and a dev sweep over the unsteered prompt and 7 layers with 100 dev questions in all 20 build templates (minimal and instruction), each generating up to 10 tokens.
\item \textbf{PriDe} (MCQA only): 20 build questions with all cyclic permutations of their options (100 prompts for 5 options) in each of the $F$ formats to estimate the prior.
\item \textbf{Contextual calibration:} 3 content-free inputs in each of the $F$ formats.
\item \textbf{Batch Calibration, few-shot prompt and ensembles:} no build step. Batch Calibration estimates its correction from the evaluated batch itself.
\end{itemize}

\paragraph{Per-query cost.} All methods answer a query with one zero-shot pass ($z$ tokens), except the few-shot prompt, which processes the demonstrations with every query ($I$ tokens, a median of 505), and the ensembles over $k$ formats, which process $k$ zero-shot prompts ($k \times z$). As such, the point after which a method with a build cost becomes cheaper than the few-shot prompt is its build cost divided by $I - z$.

\section{Sources of Prompt Variation: Missing Information, Prompt Format and Wording}\label{app:missing-info}
In this Appendix, we present the details of the comparison of the three sources of prompt variation and of the analysis of missing information.

\begin{figure}[t]
\centering
\includegraphics[width=\columnwidth]{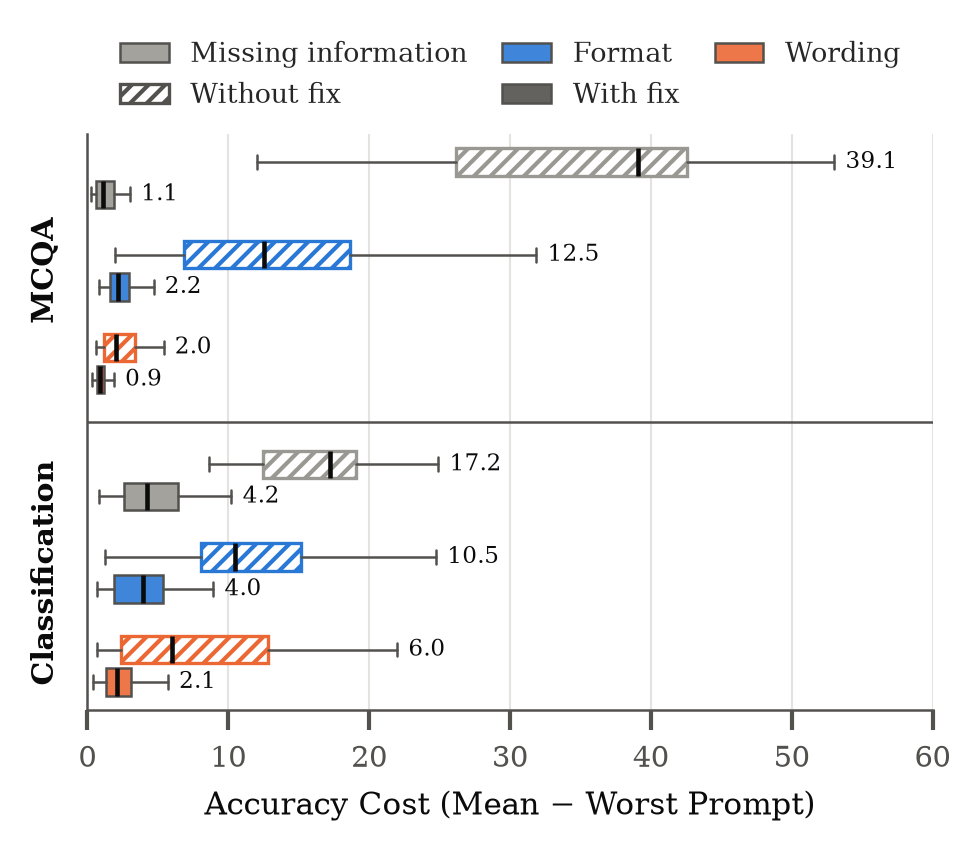}
\caption{Accuracy cost (mean minus worst prompt) of three sources of prompt variation, without (hatched) and with (solid) a targeted fix: the missing text for missing information and ShotAlign for format and wording. \textbf{Missing information matters most but is fixed in the text, while format remains and is reduced by ShotAlign, and wording matters little.}}
\label{fig:three-sources}
\end{figure}

\label{sec:three-sources}
Format is only one of several ways in which prompts for the same task differ, as large-scale studies vary many dimensions of a prompt jointly, from delimiters and answer enumerators to instruction wording \citep{habba2025dove}. In this section, we analyse the details behind Figure~\ref{fig:three-sources}, which separates three sources of variation and sensitivity by the fix they need, using the same models and datasets:

\begin{itemize}
\item \textbf{Missing information} -- the minimal templates omit the instructions, output format, the label list or the answer cue.
\item \textbf{Format} -- the 20 FormatSpread variants of a complete instruction.
\item \textbf{Wording} -- the 20 instruction templates are paraphrases of one complete instruction, with the same cue and labels.
\end{itemize}

\subsection{Missing Information}
\label{sec:missing-info}
\begin{figure*}[t]
\centering
\includegraphics[height=7.2cm]{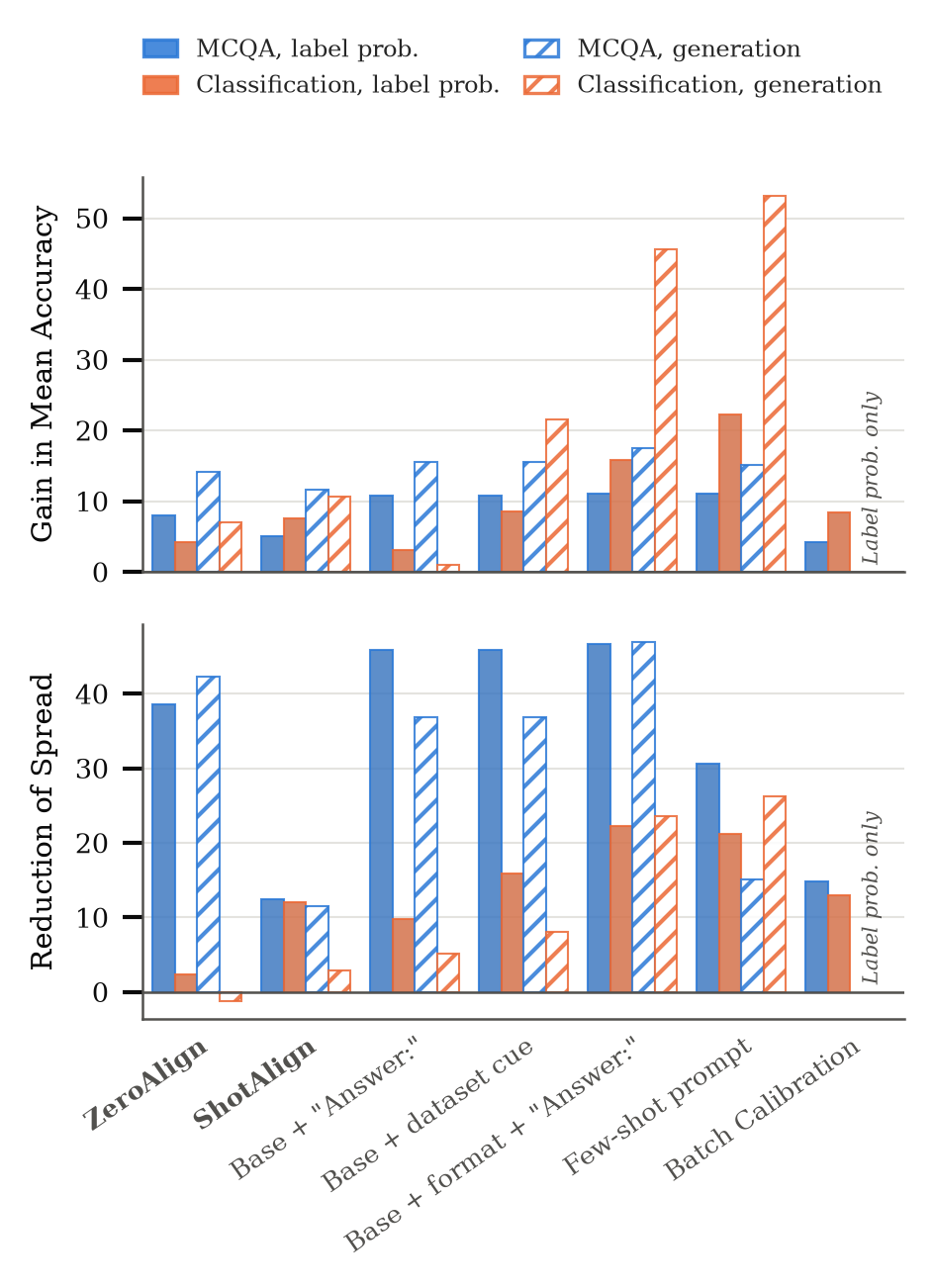}\hspace{0.04\textwidth}%
\includegraphics[height=7.2cm]{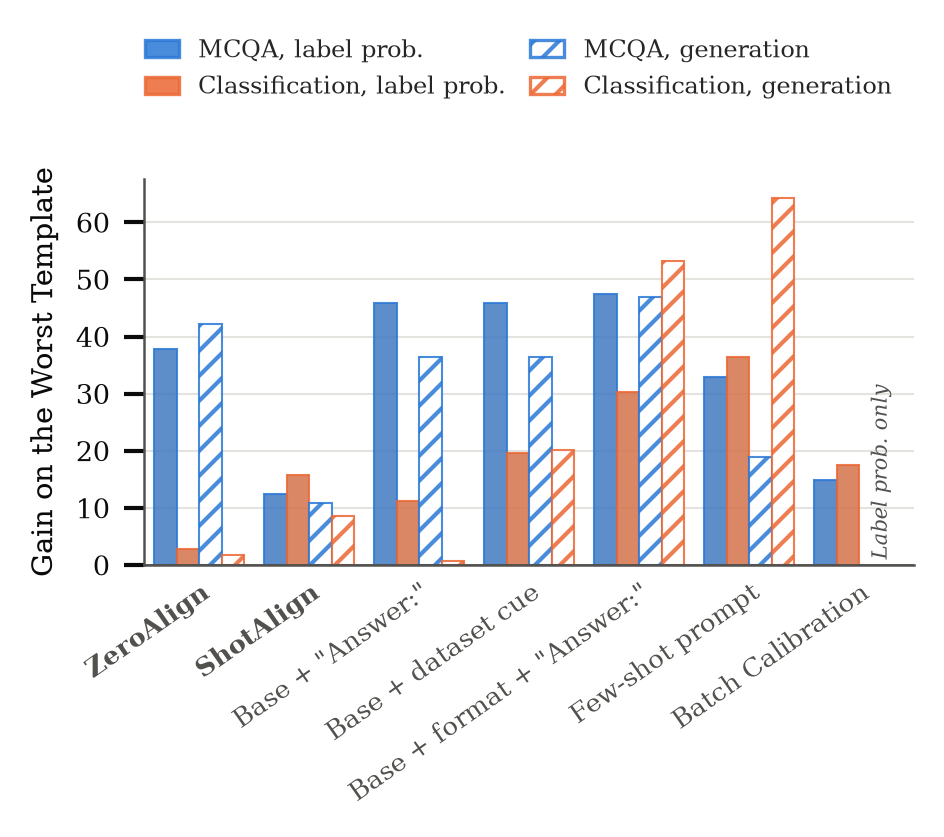}
\caption{Median gain in mean accuracy over the 10 held-out minimal templates (left, top), median reduction of their spread (left, bottom) and median gain on the worst template (right), with label-probability scoring (solid) and 10-token generation (hatched). ShotAlign is built per template. Batch Calibration reweights label scores, so it applies only to label probabilities. The dataset cue is the answer cue of the dataset's complete templates (on MCQA it is ``Answer:'', so those bars coincide). Adding the format line with the labels and ``Answer:'' as text raises mean accuracy and the worst template, and reduces the spread, more than both steering methods.}
\label{fig:missing-info}\label{fig:missing-info-worst}
\end{figure*}

In this section, we investigate whether a shared vector can repair prompts that lack information, or whether this information is better written into the prompt. The results are presented in Figure~\ref{fig:missing-info} and Table~\ref{tab:missing-info}.

\paragraph{ZeroAlign.}\label{sec:zeroalign} To test where steering stops working, we use \textbf{ZeroAlign}, a shared vector designed to target missing information rather than format. It builds the steering vector using the mean state of complete instruction templates minus the mean state of underspecified (minimal) templates. We select its layer, strength, positions and scope on dev with a guard that keeps complete prompts within 2 points of base. In our experiments, we compare it with simply adding the missing text.

\begin{table}[t]
\centering
\small
\setlength{\tabcolsep}{4pt}
\begin{tabular*}{\columnwidth}{@{\extracolsep{\fill}}lrrrr@{}}
\toprule
& \multicolumn{2}{c}{\textbf{MCQA}} & \multicolumn{2}{c}{\textbf{Cls}} \\
\cmidrule(lr){2-3}\cmidrule(lr){4-5}
& \textbf{Mean}$\uparrow$ & \textbf{Worst}$\uparrow$ & \textbf{Mean}$\uparrow$ & \textbf{Worst}$\uparrow$ \\
\midrule
ZeroAlign & +8.1 & +37.8 & +4.2 & +2.9 \\
ShotAlign & +5.0 & +12.4 & +7.6 & +15.7 \\
Batch Calibration & +4.3 & +14.9 & +8.4 & +17.6 \\ \midrule
+ ``Answer:'' & +10.7 & +45.9 & +3.1 & +11.2 \\
+ labels + ``Answer:'' & +11.0 & +47.5 & +15.8 & +30.3 \\
Few-shot prompt & +11.0 & +33.0 & +22.3 & +36.4 \\
\bottomrule
\end{tabular*}
\caption{Median gain in mean accuracy and on the worst template for missing information using the minimal prompt templates. \textbf{Adding the missing information (answer cue/labels) fixes the majority of the sensitivity, even performing close to the few-shot prompt.}}
\label{tab:missing-info}
\end{table}

\textbf{Missing information is by far the largest source of sensitivity.} The median spread across minimal templates reaches $50.0$ points on MCQA and $28.3$ on classification. Format comes next, at $17.4$ and $16.0$ points, while rewording a complete instruction matters least, at $3.6$ and $9.8$ points. Figure~\ref{fig:three-sources} shows the same ordering for the accuracy cost of each source, i.e., the mean minus the worst prompt.

\textbf{ZeroAlign repairs the worst minimal template on MCQA, but not on classification.} ZeroAlign, the difference between complete and minimal templates, raises the worst minimal template by $37.8$ points on MCQA, about the level of the few-shot prompt ($33.0$), and keeps complete prompts within $0.3$ points of Base. However, it does little on classification ($2.9$), and on MCQA, its effect depends on selecting its configuration on dev ($4.5$ at a fixed default).

\textbf{The vector mostly encodes an answer slot.} In a component ablation (3 models, 4 datasets), every vector built without the answer cue fails. On MCQA, the cue together with the output-format line reproduces the full vector ($41.8$ vs. $40.3$), while the task description adds nothing. As such, writing this information into the prompt is both simpler and better. On the worst template, the format line with the labels and ``Answer:'' gains $47.5$ (MCQA) and $30.3$ (classification) points, against $37.8$ and $2.9$ for ZeroAlign.

\textbf{The text edits also raise mean accuracy and reduce the spread the most.} The mean accuracy over the minimal templates shows the same ordering, with $11.0$ (MCQA) and $15.8$ (classification) for the format line with the labels and ``Answer:'', against $8.1$ and $4.2$ for ZeroAlign. In addition, this edit reduces the spread the most, by a median of $46.7$ points on MCQA (from $50.0$) and $22.2$ on classification (from $28.3$). Appending ``Answer:'' beats ZeroAlign in 45 out of 48 MCQA cells, and the format line with the label list closes most of the gap on classification (better than ZeroAlign in 31 out of 32 cells). On MCQA, a partial description of the output even beats the few-shot prompt. On the other hand, the demonstrations still add more on classification, as the minimal prompts also lack the meaning of the labels. This is consistent with~\citet{yang2025prompts}, who find that specifying more requirements is not always better -- in long generation tasks, a requirement is followed $98.7\%$ of the time when stated alone, but only $80$--$85\%$ of the time when 19 are stated together. In contrast, our edits add only one or two short items without which the answer is not defined. As such, \textbf{missing information is best written into the prompt}, leaving steering for complete prompts in formats the developer does not control.

\textbf{Missing information behaves differently from format, as a partial description of the output competes with the demonstrations.} Appending the answer cue and the label list recovers more than the few-shot prompt on MCQA ($47.5$ vs. $33.0$) and most of its gain on classification ($30.3$ vs. $36.4$), where the label semantics are also missing. This fits the view that a partial description can be worth many demonstrations for the aspects of the task it fixes~\citep{nguyen2026description}. However, as their setting is theoretical and numeric, we use it only as an analogy.

\subsection{Variation in Wording}
\label{app:paraphrases}

In this section, we present the full results for paraphrases. The 20 complete instruction templates of each dataset are paraphrases of one instruction, with the same answer cue and labels (Appendix~\ref{app:paraphrase-templates}). Table~\ref{tab:paraphrases} gives the results of every method over all 20 paraphrases, over the 10 held-out ones, and over the 6 held-out paraphrases that F2C did not see in training (as it is trained on the four templates of the format experiment).

\textbf{ShotAlign transfers to paraphrases unchanged and helps consistently, but modestly.} Each paraphrase is shifted onto the few-shot state pooled over the paraphrases. Over all 20 paraphrases, one-layer ShotAlign gains $1.8$ (MCQA) and $4.2$ (classification) on the worst paraphrase, against $4.1$ and $15.0$ for the few-shot prompt. Sequential ShotAlign helps more on classification, with $1.8$ and $7.8$ on the worst paraphrase and $0.9$ and $2.4$ in mean accuracy over all 20 (vs. $1.1$ and $2.1$ in mean accuracy for one layer). On the 10 held-out paraphrases, ShotAlign gains $1.6$ and $2.9$ on the worst paraphrase (sequential $1.5$ and $4.1$). All gains are medians of per-cell gains, so they can differ in order from the medians of accuracy in Table~\ref{tab:paraphrases}. In addition, we find that demonstrations in the paraphrase's own wording are not needed, as a target built from the other paraphrases gives the same result. On the other hand, the ranking against input-dependent methods reverses on classification, where LTV and the ensemble over all paraphrases gain more on the worst paraphrase than one-layer ShotAlign ($10.4$ and $7.8$ vs. $4.2$; sequential ShotAlign matches the ensemble with $7.8$). We observe that, at the selected layer, paraphrase variation is as constant as format variation (91\% vs. 92\% offset in 12 classification cells). However, it is a third as large and becomes less constant deeper in the model (68\% vs. 81\% at the last grid layer), where one shift cannot follow it. As such, \textbf{steering works best for the most surface-like variation, and its advantage fades as the variation becomes more about meaning}.

\begin{table*}[t]
\centering
\footnotesize
\begin{tabular}{lrrrrrr}
\toprule
 & \multicolumn{3}{c}{\textbf{MCQA (48 cells)}} & \multicolumn{3}{c}{\textbf{Classification (32 cells)}} \\
\cmidrule(lr){2-4}\cmidrule(lr){5-7}
\textbf{Method} & \textbf{Worst}$\uparrow$ & \textbf{Spread}$\downarrow$ & \textbf{Mean}$\uparrow$ & \textbf{Worst}$\uparrow$ & \textbf{Spread}$\downarrow$ & \textbf{Mean}$\uparrow$ \\
\midrule
\multicolumn{7}{l}{\textit{All 20 paraphrases}} \\
Base & 76.1 & 3.6 & 79.0 & 62.9 & 9.8 & 69.4 \\
ShotAlign, one layer & 78.2 & 1.9 & 80.5 & 69.2 & 4.9 & 72.3 \\
\quad target from other paraphrases & 78.1 & 1.9 & 80.5 & 69.2 & 4.7 & 72.3 \\
ShotAlign, sequential & 78.9 & 1.8 & 80.5 & 69.8 & 3.7 & 72.0 \\
MeanAlign & 77.1 & 2.6 & 79.2 & 63.6 & 7.8 & 69.5 \\
Few-shot shift & 77.3 & 2.1 & 80.4 & 68.8 & 7.2 & 71.8 \\
Few-shot prompt & 82.0 & 0.9 & 82.9 & 77.6 & 1.8 & 79.3 \\
F2C & 79.0 & 1.9 & 80.1 & 69.9 & 4.8 & 72.5 \\
LTV & 78.3 & 2.4 & 79.7 & 71.1 & 3.3 & 74.8 \\
Ensemble, all paraphrases & 80.3 & 0.0 & 80.3 & 71.6 & 0.0 & 71.6 \\
Ensemble, 5 paraphrases & 78.5 & 1.4 & 79.7 & 69.4 & 3.3 & 70.8 \\
Batch Calibration & 77.6 & 2.6 & 79.4 & 66.9 & 4.3 & 69.7 \\
Contextual calibration & 74.4 & 3.7 & 78.3 & 63.9 & 10.1 & 68.9 \\
PriDe & 77.8 & 2.5 & 79.5 & -- & -- & -- \\
Instruction Vector & 75.5 & 3.9 & 78.1 & 62.1 & 11.8 & 69.6 \\
I2CL & 69.7 & 2.7 & 71.5 & 64.5 & 3.8 & 67.3 \\
Random control & 72.9 & 5.6 & 77.2 & 55.3 & 17.1 & 69.2 \\
\midrule
\multicolumn{7}{l}{\textit{10 held-out paraphrases}} \\
Base & 76.8 & 2.8 & 79.1 & 65.1 & 9.1 & 69.9 \\
ShotAlign, one layer & 79.7 & 1.7 & 80.7 & 70.7 & 3.8 & 72.4 \\
ShotAlign, sequential & 79.0 & 1.6 & 80.4 & 70.0 & 3.0 & 72.1 \\
Few-shot prompt & 82.5 & 0.8 & 82.9 & 78.1 & 1.5 & 79.5 \\
F2C & 79.0 & 1.5 & 80.1 & 70.1 & 4.8 & 72.7 \\
LTV & 78.4 & 2.1 & 79.5 & 73.3 & 3.1 & 74.8 \\
Ensemble, all paraphrases & 80.3 & 0.1 & 80.3 & 71.3 & 0.1 & 71.4 \\
Batch Calibration & 77.7 & 2.2 & 79.3 & 68.7 & 3.8 & 70.5 \\
\midrule
\multicolumn{7}{l}{\textit{6 held-out paraphrases not used to train F2C}} \\
Base & 78.9 & 1.6 & 79.7 & 67.2 & 7.2 & 69.9 \\
ShotAlign, one layer & 79.8 & 1.4 & 80.6 & 70.7 & 3.0 & 72.3 \\
ShotAlign, sequential & 79.8 & 1.2 & 80.4 & 70.0 & 2.6 & 71.8 \\
Few-shot prompt & 82.6 & 0.6 & 82.9 & 78.2 & 1.3 & 79.6 \\
F2C & 79.4 & 1.0 & 81.0 & 70.1 & 4.3 & 71.3 \\
LTV & 78.8 & 1.5 & 79.6 & 73.3 & 2.7 & 74.8 \\
Ensemble, all paraphrases & 80.1 & 0.1 & 80.2 & 71.3 & 0.1 & 71.3 \\
Batch Calibration & 78.6 & 1.6 & 79.4 & 68.7 & 3.3 & 70.0 \\
\bottomrule
\end{tabular}
\caption{Median accuracy (\%) on the worst paraphrase, spread (best minus worst) and mean accuracy over the paraphrases of a complete instruction (label probabilities, test split). The few-shot prompt has the highest worst-paraphrase and mean accuracy on every set of paraphrases.}
\label{tab:paraphrases}
\end{table*}

\section{Transferring the Few-Shot Shift Across Datasets}\label{app:transfer}

\begin{table*}[!t]
\centering
\small
\begin{tabular*}{\textwidth}{@{\extracolsep{\fill}}lrrrrrrrr@{}}
\toprule
 & \multicolumn{4}{c}{\textbf{Layer selected on the target's dev split}} & \multicolumn{4}{c}{\textbf{Layer of the source datasets}} \\
\cmidrule(lr){2-5}\cmidrule(lr){6-9}
 & \multicolumn{2}{c}{\textbf{MCQA}} & \multicolumn{2}{c}{\textbf{Cls}} & \multicolumn{2}{c}{\textbf{MCQA}} & \multicolumn{2}{c}{\textbf{Cls}} \\
\cmidrule(lr){2-3}\cmidrule(lr){4-5}\cmidrule(lr){6-7}\cmidrule(lr){8-9}
\textbf{Few-shot shift} & \textbf{Mean}$\uparrow$ & \textbf{Worst}$\uparrow$ & \textbf{Mean}$\uparrow$ & \textbf{Worst}$\uparrow$ & \textbf{Mean}$\uparrow$ & \textbf{Worst}$\uparrow$ & \textbf{Mean}$\uparrow$ & \textbf{Worst}$\uparrow$ \\
\midrule
Own ShotAlign & +3.9 & +15.7 & +2.9 & +11.0 & -- & -- & -- & -- \\
MeanAlign alone & +1.3 & +8.3 & +1.8 & +9.5 & -- & -- & -- & -- \\
Random direction & +0.7 & +7.3 & +1.5 & +7.3 & -- & -- & -- & -- \\
\midrule
\multicolumn{9}{l}{\textit{Pooled sources}} \\
\quad Same-type datasets & +3.7 & +16.0 & +2.6 & +9.8 & +4.2 & +14.7 & +1.8 & +9.0 \\
\quad Other-type datasets & +2.2 & +9.2 & +2.3 & +11.8 & +1.3 & +5.1 & +2.2 & +11.2 \\
\quad All other datasets & +3.8 & +14.3 & +2.1 & +9.4 & +3.7 & +13.1 & +2.4 & +10.6 \\
\midrule
\multicolumn{9}{l}{\textit{Single source}} \\
\quad CommonsenseQA & +4.3 & +15.9 & +2.7 & +11.8 & +3.7 & +14.2 & +2.1 & +7.6 \\
\quad ARC-Challenge & +4.4 & +16.3 & +2.9 & +11.7 & +4.6 & +15.4 & +2.9 & +11.1 \\
\quad MMLU & +2.7 & +14.2 & +2.5 & +10.0 & +3.9 & +15.9 & +1.7 & +8.2 \\
\quad OpenBookQA & +2.8 & +15.6 & +3.0 & +10.1 & +3.7 & +14.7 & +2.4 & +10.7 \\
\quad PIQA & +4.1 & +14.8 & +2.5 & +10.1 & +1.8 & +13.6 & +0.9 & +8.4 \\
\quad SST-2 & +2.0 & +9.9 & +3.1 & +9.2 & +1.2 & +5.0 & +1.0 & +6.3 \\
\quad ISEAR & +2.2 & +8.7 & +2.4 & +11.6 & $-$1.6 & +3.5 & $-$1.0 & +5.2 \\
\quad TREC & +1.4 & +6.7 & +1.1 & +5.4 & +0.9 & +4.6 & $-$0.3 & +2.7 \\
\quad MNLI & +2.4 & +8.7 & +2.8 & +12.0 & +1.4 & +2.6 & +1.9 & +8.3 \\
\bottomrule
\end{tabular*}
\caption{Median gain over Base in mean accuracy across formats and on the worst format when the few-shot shift of ShotAlign is replaced by the shift of other datasets, with the target's own MeanAlign (5 models, 30 MCQA and 20 classification cells; single-source rows exclude the cells where the source is the target, and MMLU-Pro is only a target). Own ShotAlign, MeanAlign alone and the random direction use the layer selected on the target's dev split. \textbf{Same-type MCQA sources and MCQA sources for classification match the own shift, while classification sources, especially TREC and ISEAR at their own layer, transfer poorly.}}
\label{tab:transfer-full}
\end{table*}

In this Appendix, we present the full results of transferring the few-shot shift across tasks, which are summarised in Section~\ref{sec:transfer}. For each model and dataset, we use the cheap build of ShotAlign (Section~\ref{sec:setup}). The few-shot shift of a source dataset is its few-shot shift $\tau_t - \bar{\mu}_t$ averaged over its 4 templates, and for pooled sources it is further averaged over the source datasets. The transferred vector of format $f$ of the target is this shift added to the target's MeanAlign $\bar{\mu}_t - \mu_f$. We apply it either at the layer selected for the sources (for pooled sources, the median of their layers, rounded to the grid), which uses no labelled data of the target and is the one reported in Section~\ref{sec:transfer}, or at the layer selected on the 50 dev questions of the target, as for ShotAlign. As a control, we replace the shift by a random Gaussian direction with the norm of the shift pooled over all other datasets. The evaluation uses the 5 models with up to 8B parameters (Llama-3.2-3B, Llama-3.1-8B, Qwen3-4B, Qwen3-8B and Ministral-3-8B) and all 10 datasets, on their full test splits. MMLU-Pro is used only as a target, so the sources are always among the other 9 datasets. As this uses 5 of the 8 models, the gains of own ShotAlign differ from the ones in Table~\ref{tab:main-results}. The results are presented in Table~\ref{tab:transfer-full}.

\textbf{The transfer between MCQA datasets holds for each source and for both layers.} Each single MCQA source gains $1.8$--$4.6$ points in mean accuracy and $13.6$--$16.3$ on the worst format on the other MCQA datasets, against $3.9$ and $15.7$ for the own shift. MMLU-Pro, with 10 options instead of at most 5, gets almost the full gain from the other MCQA datasets in 4 of the 5 models (e.g., $2.5$ vs. $2.4$ points in mean accuracy for Llama-3.1-8B). In addition, the shifts of MCQA datasets have a median cosine similarity of $0.87$--$0.94$ per model at the selected layer (MMLU-Pro included), against $0.63$--$0.75$ between classification datasets and $0.51$--$0.65$ between the two task types. The norms of the shifts are similar across datasets (e.g., $3.1$--$4.4$ for Llama-3.1-8B at layer 8), so the differences do not come from the size of the vector.

\textbf{Classification sources transfer poorly, mainly at their own layer.} At the layer of the source, the shift from classification datasets gains no more than MeanAlign alone on MCQA ($1.3$ and $5.1$ against $1.3$ and $8.3$), and single classification sources gain at most $1.4$ points in mean accuracy on MCQA and $1.9$ on classification, with ISEAR even below Base on both. The transfer between classification datasets fails mostly on TREC as the target, where the shift from the other classification datasets lowers the mean accuracy below Base by $2.7$ (Llama-3.1-8B), $5.5$ (Llama-3.2-3B) and $8.2$ (Qwen3-8B) points. Selecting the layer on the target's dev split removes most of these losses, and the shift from classification datasets then adds $0.9$ points in mean accuracy and $0.9$ on the worst format over MeanAlign on MCQA, while the random direction adds nothing. As such, the shifts share a part that helps every task, but the part specific to classification labels does not transfer.

\section{Ablations}\label{app:ablations}
In this Appendix, we present all the ablations of ShotAlign that are summarised in Section~\ref{sec:ablations}, together with the comparison with LTV and the effect of model size.

\subsection{ShotAlign Components and Why It Works}\label{sec:why-it-works}
\begin{table}[t]
\centering
\small
\begin{tabularx}{\columnwidth}{Xrrrr}
\toprule
 & \multicolumn{2}{c}{\textbf{MCQA}} & \multicolumn{2}{c}{\textbf{Cls}} \\
\cmidrule(lr){2-3}\cmidrule(lr){4-5}
\textbf{Variant} & \textbf{Mean}$\uparrow$ & \textbf{Worst}$\uparrow$ & \textbf{Mean}$\uparrow$ & \textbf{Worst}$\uparrow$ \\
\midrule
ShotAlign, one layer (per-format shift onto the few-shot target) & +4.2 & +15.6 & +3.4 & +11.7 \\
few-shot shift only (per template) & +3.4 & +8.9 & +1.8 & +3.8 \\
few-shot shift pooled over all 80 formats & +3.4 & +8.7 & +1.6 & +2.8 \\
MeanAlign (per-format shift onto the zero-shot mean) & +1.3 & +8.6 & +1.0 & +6.7 \\
label-shift control & +0.8 & +2.6 & +0.1 & +0.8 \\
\bottomrule
\end{tabularx}
\caption{Median gain in mean accuracy across formats and on the worst format of one-layer ShotAlign and its parts, all at ShotAlign's selected layer (48 MCQA, 32 classification cells). At its own dev-selected layer, MeanAlign gives +1.5 and +8.1 (MCQA) and +1.3 and +6.6 (classification). Removing either part costs much of the worst-format gain, and MeanAlign alone adds little mean accuracy. Cls: classification.}
\label{tab:vector-parts}
\end{table}

In this section, we analyse the parts of the vector at one layer, where they can be separated. The results are presented in Table~\ref{tab:vector-parts}, which reports the median gain over Base in mean accuracy across formats and in the worst-format accuracy.

\textbf{Removing either part of $v_f$ costs much of the gain.} The loss is $19$--$69\%$ on MCQA and $47$--$71\%$ on classification in mean accuracy, and about half on MCQA and $43$--$68\%$ on classification on the worst format. The few-shot shift (an in-context vector) raises all formats together, but leaves their offsets. As such, it keeps most of the mean gain on MCQA ($3.4$ vs. $4.2$), but little of the worst-format gain, and ShotAlign beats it on the worst format in 48 out of 48 MCQA and 31 out of 32 classification cells. On the other hand, MeanAlign alone equalises the formats at the zero-shot level. As such, it raises the worst format but hardly the mean ($1.3$ and $1.0$), and ShotAlign beats it on the worst format in 48 out of 48 and 28 out of 32 cells. However, the target need not come from the format at hand. Building it from 3 random formats gives $4.1$ and $3.0$ in mean accuracy and $15.0$ and $11.3$ on the worst format (mean of three random draws). In addition, whose demonstrations build the target hardly matters (Appendix~\ref{app:ablations-more}).

\textbf{Format sensitivity is mostly an offset.}\label{app:discussion} One constant vector per format removes most of the accuracy spread (Section~\ref{sec:comparison}), and MeanAlign alone already equalises the formats (Table~\ref{tab:vector-parts}). We confirm this with a direct measurement. For question $q$, let $V$ be the mean over formats and questions of $\lVert h_f(q) - m_q \rVert^2$, where $m_q$ is the mean state over formats, and let $O$ be the variance across formats of the per-format means $\mu_f$, i.e., the part of $V$ that is the same for every question. At the selected layer, we observe $O/V$ of about 92\% (median over 12 classification cells, 3 models $\times$ 4 datasets, build questions), while we did not measure the MCQA cells. Part of this is expected, as formats often end in different tokens (``Answer:'' vs. ``answer -'') and the state at the last position reflects that token. However, the accuracy results show that removing this offset is what matters. This also explains why a single vector per format suffices and why it can be estimated from 10 unlabelled questions -- a mean converges fast, while a map does not. This matches \citet{han2026revisiting}, for whom averaging task vectors over queries helps when the attention of the model over the demonstrations is stable across queries and hurts when it is not, although we measure the stability in the hidden state, not in the attention. Finally, it explains the comparison with calibration. Batch and contextual calibration correct the per-format offset of the output distribution, while ShotAlign corrects it in the hidden state, before the nonlinear layers of the model turn it into a different answer. The hidden-state correction is much stronger on MCQA ($15.6$ vs. $4.8$), which suggests that there the offset changes more than the label prior. The label-shift control of ShotAlign ($2.6$) points in the same direction.

\textbf{Few-shot states act as a format-invariant reference.} Demonstrations make the model robust to format, and the pooled few-shot state is a natural target that does not belong to any one format. ShotAlign borrows this robustness without using the demonstrations at inference. MeanAlign alone equalises the formats, but at the zero-shot accuracy. On the other hand, the few-shot shift alone raises the accuracy, but keeps the offsets. Neither part is new on its own, and \textbf{it is their combination that works}.

\subsection{Data Budget, and the Comparison With LTV}\label{sec:data-budget}\label{app:ltv}
\begin{figure*}[t]
\centering
\includegraphics[width=0.8\textwidth]{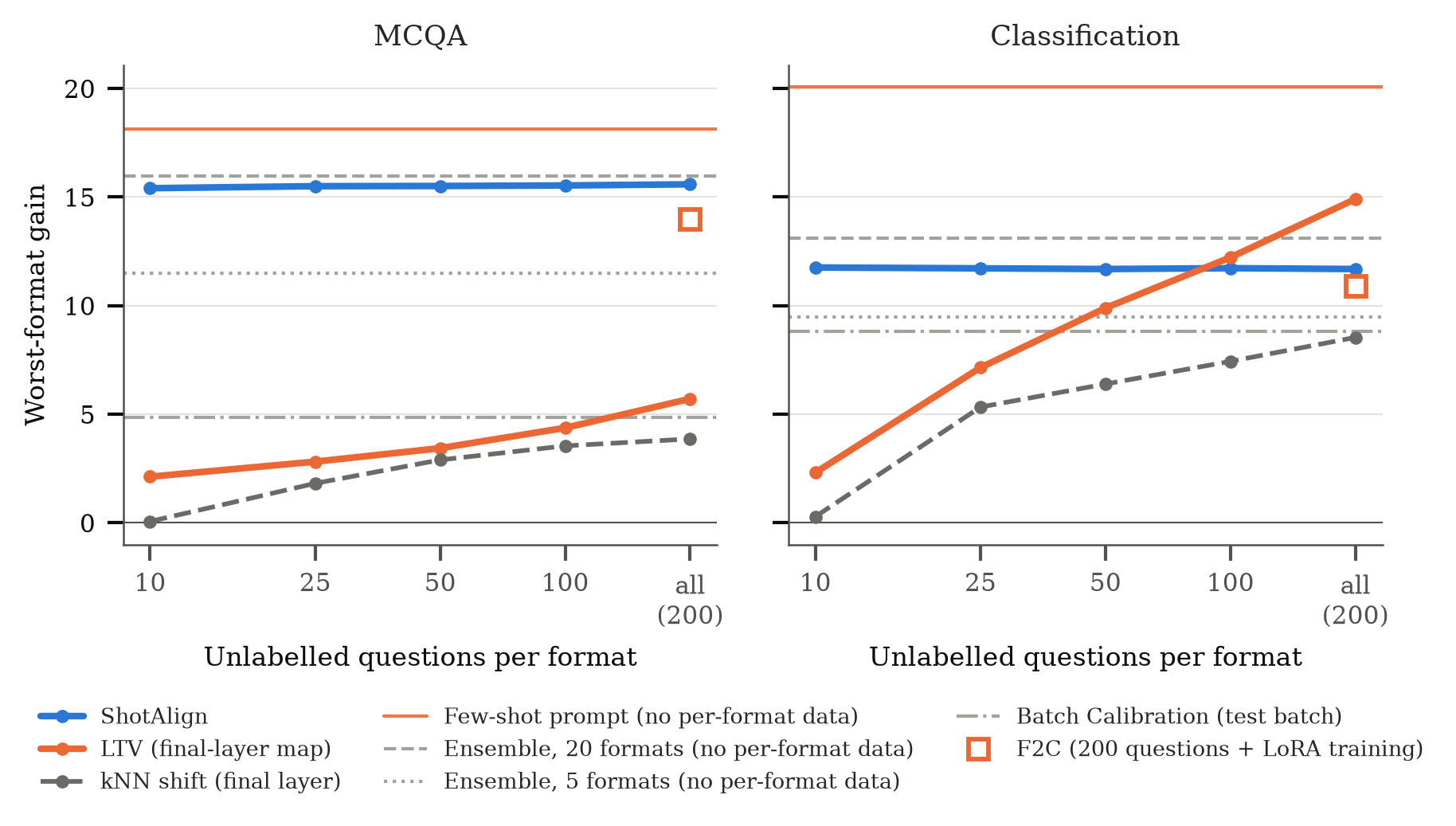}
\caption{Median worst-format gain against the number of unlabelled questions per format, with LTV and a nearest-neighbour shift at the final layer refitted on the same questions. Horizontal lines mark methods that need no per-format build questions, and the square marks F2C, trained on 200 questions. ShotAlign is flat from 10 questions.}
\label{fig:questions-per-format}
\end{figure*}

In this section, we analyse how many unlabelled questions per format ShotAlign needs, and compare it with LTV, which fits a map instead of computing means. Figure~\ref{fig:questions-per-format} varies the number N of unlabelled questions per format for the one-layer form end to end, with both the target and the zero-shot means using the same N questions.

\textbf{ShotAlign needs means, not a fitted map.} One-layer ShotAlign is flat from N = 10 ($11.8$ on classification and $15.4$ on MCQA, the same as with 200). Here, we use the layer chosen for the full build, which the cheap build replaces by a choice on 50 dev questions. However, sequential ShotAlign is not flat. With a 10-question target, it gains $10.3$ on MCQA and $3.8$ on classification, and lowers the mean accuracy on classification by $2.7$ points (Section~\ref{sec:ablations}).

\paragraph{LTV.} LTV \citep{kwon2026distributional} fits, for each format, a ridge map from the zero-shot state to the difference between the few-shot and the zero-shot state. The map acts at the last layer (after the final norm) and the last position, with $\lambda$ chosen on dev. In the analyses below, we refit LTV and its variants on cached final-layer states of the build questions and score the test questions in label space, i.e., as the argmax over the label rows of the output embedding, which equals the argmax of the label log-probabilities. The analyses cover all 80 cells (48 MCQA, 32 classification). Base accuracies computed this way differ from the main runs by at most $1.1$ points, and LTV on all build questions gives $5.7$ and $14.9$ here against $5.6$ and $14.7$ in Table~\ref{tab:main-results}.

\textbf{Unlike ShotAlign, LTV needs data.} In Table~\ref{tab:ltv-lowdata}, we refit LTV on $N$ random build questions per format, using the same questions for every format, 3 random subsets per $N$ and the mean over the subsets per cell, and compare it with the end-to-end budget run of ShotAlign. On classification, LTV gains $2.3$, $7.2$, $9.9$, $12.2$ and $14.9$ on the worst format at $N$ = 10, 25, 50, 100 and 200, and passes ShotAlign only between 50 and 100 questions (ShotAlign is better in 30 out of 32 cells at $N = 10$ and 11 out of 32 at $N = 200$). On MCQA, ShotAlign is better in every cell at every $N$. In mean accuracy, the crossing comes earlier -- on classification, LTV gains $0.2$ at $N = 10$ and $6.2$ at $N = 200$, against $3.4$ to $3.5$ for ShotAlign, and passes it between 25 and 50 questions. On TREC, LTV passes ShotAlign on the worst format between 25 and 50 questions.

\begin{table}[h]
\centering
\footnotesize
\setlength{\tabcolsep}{4pt}
\resizebox{\columnwidth}{!}{%
\begin{tabular}{rrrrrrrrrr}
\toprule
 & \multicolumn{6}{c}{\textbf{Worst format}$\uparrow$} & \multicolumn{3}{c}{\textbf{Mean, Cls}$\uparrow$} \\
\cmidrule(lr){2-7}\cmidrule(lr){8-10}
 & \multicolumn{3}{c}{\textbf{LTV}} & \multicolumn{2}{c}{\textbf{SA}} & \textbf{SA} & & & \textbf{SA} \\
\cmidrule(lr){2-4}\cmidrule(lr){5-6}
$N$ & MCQA & Cls & TREC & Cls & TREC & better & LTV & SA & better \\
\midrule
10 & +2.1 & +2.3 & +3.8 & +11.8 & +8.7 & 30/32 & +0.2 & +3.5 & 28/32 \\
25 & +2.8 & +7.2 & +7.7 & +11.7 & +8.6 & 28/32 & +1.6 & +3.5 & 25/32 \\
50 & +3.4 & +9.9 & +11.7 & +11.7 & +8.6 & 24/32 & +3.7 & +3.4 & 19/32 \\
100 & +4.4 & +12.2 & +14.9 & +11.7 & +8.3 & 14/32 & +5.4 & +3.4 & 13/32 \\
200 & +5.7 & +14.9 & +18.1 & +11.7 & +8.4 & 11/32 & +6.2 & +3.4 & 8/32 \\
\bottomrule
\end{tabular}}
\caption{Median gain on the worst format and in mean accuracy (classification) of LTV and one-layer ShotAlign (SA) with $N$ unlabelled questions per format (MCQA 48 cells, classification 32, TREC 8). ShotAlign gains +15.4 to +15.6 on the worst format and +3.9 to +4.2 in mean accuracy on MCQA at every $N$. SA better: classification cells where ShotAlign has the higher accuracy. At $N = 200$, ShotAlign is the full build. Cls: classification.}
\label{tab:ltv-lowdata}
\end{table}

\subsection{Further Ablations}\label{app:ablations-more}
In this section, we present the remaining ablations of the full build, varying one choice at a time (Table~\ref{tab:ablations}). The parts of the vector are analysed in Table~\ref{tab:vector-parts} and the number of unlabelled questions in Figure~\ref{fig:questions-per-format} (flat from 10 questions per format, Appendix~\ref{sec:data-budget}), so we do not repeat them here.

\begin{table*}[t]
\centering
\small
\setlength{\tabcolsep}{3pt}
\begin{tabularx}{0.8\textwidth}{Xrrrrr}
\toprule
& \multicolumn{2}{c}{\textbf{MCQA}} & \multicolumn{2}{c}{\textbf{Cls}} & \\
\cmidrule(lr){2-3}\cmidrule(lr){4-5}
\textbf{Variant} & \textbf{Mean}$\uparrow$ & \textbf{Worst}$\uparrow$ & \textbf{Mean}$\uparrow$ & \textbf{Worst}$\uparrow$ & \textbf{Cells} \\
\midrule
ShotAlign, full build (target from 20 formats) & +4.2 & +15.6 & +3.4 & +11.7 & 48 / 32 \\
\quad target from 1 format & +3.9 & +13.5 & +2.9 & +9.0 & 48 / 32 \\
\quad target from 3 formats & +4.1 & +15.0 & +3.0 & +11.3 & 48 / 32 \\
\quad target from 5 formats & +4.1 & +15.3 & +3.3 & +11.6 & 48 / 32 \\
\quad without the format's own demonstrations & +4.2 & +15.5 & +3.4 & +11.7 & 48 / 32 \\
\quad only other templates' demonstrations & +4.2 & +15.7 & +3.6 & +11.6 & 48 / 32 \\
\quad sequential, 6 grid layers & +4.1 & +15.2 & +4.9 & +12.5 & 48 / 32 \\
\midrule
\multicolumn{6}{l}{\emph{CommonsenseQA (MCQA columns) and TREC (Cls columns)}} \\
ShotAlign, full build & +3.4 & +15.7 & +2.8 & +8.4 & 8 / 8 \\
\quad one early layer (4 tried) & +0.4--1.0 & +2.9--5.7 & +0.4--1.2 & +4.8--6.0 & 8 / 8 \\
\quad sequential, early + grid layers & +3.6 & +15.0 & +3.9 & +12.2 & 8 / 8 \\
\quad last 1 or 2 tokens (dev) & +3.4 & +15.6 & +2.7 & +8.9 & 8 / 8 \\
\quad gated strength per format & +3.4 & +15.4 & +2.9 & +8.7 & 8 / 8 \\
\midrule
\multicolumn{6}{l}{\emph{At the last layer}} \\
constant shift (ShotAlign's vector) & +0.9 & +3.5 & $-$0.2 & +0.4 & 48 / 32 \\
\quad gated strength per format & +0.9 & +3.6 & $-$0.1 & +0.4 & 48 / 32 \\
\quad cluster shift & +0.5 & +2.9 & +0.1 & +3.0 & 48 / 32 \\
\quad kNN shift & +1.2 & +3.9 & +3.7 & +8.5 & 48 / 32 \\
LTV (reference) & +1.8 & +5.7 & +6.2 & +14.9 & 48 / 32 \\
\bottomrule
\end{tabularx}
\caption{Median gain over Base of ShotAlign variants in mean accuracy across formats and in worst-format accuracy (full build: 200 questions, layer selected on dev; each row above the last-layer block changes one choice). Cells: MCQA / classification cells where the variant exists. Targets from 1, 3 or 5 formats: mean over three random draws per cell. Last-layer rows are scored in label space from cached final-layer states. Cls: classification.}
\label{tab:ablations}
\end{table*}

\textbf{Pooling the few-shot target over 3 or 5 formats costs little.} The medians are within 0.4 points of 20 formats in mean accuracy and within 0.6 on the worst format, and single draws of 3 formats give $14.6$ to $15.2$ on the worst MCQA format and $11.0$ to $11.7$ on classification. On the other hand, \textbf{one format is a risky target}. The full target is better in 44 out of 48 and 29 out of 32 cells on the worst format (43 out of 48 and 28 out of 32 in mean accuracy), and one draw drops Qwen3-14B on TREC to 22.7\% worst-format accuracy, below its base of 60.4\%. However, whose demonstrations build the target does not matter. Leaving out the own few-shot prompt of the steered format changes no cell by more than $0.3$ points ($0.1$ in mean accuracy), and a target from only the prompts of the other templates changes no cell by more than $0.9$ ($0.5$). As such, a format seen only at test time can be served from demonstrations written in other formats.

\textbf{Steering one early layer is far weaker than steering the selected layer.} This holds on both tasks (for about layers 1, 2, 4 and 6 of 32, scaled to depth), even when the best early layer is chosen on test ($5.8$ on CommonsenseQA, $6.5$ on TREC). In addition, adding the early layers to sequential ShotAlign changes little ($15.0$ and $12.2$ vs. $15.0$ and $11.8$ for the six grid layers alone). We discuss the target of the sequential form below, and its comparison with other methods in Section~\ref{sec:comparison}.

\textbf{Sequential ShotAlign needs a better target than the one-layer form}, which makes it expensive to build ($8$--$14$M tokens, almost all for the few-shot target over 200 questions in 80 formats, Appendix~\ref{app:cost}). In the cheap setting it fails, with $10.3$ on the worst MCQA format and $3.8$ on classification (one-layer better in 36 out of 48 and 29 out of 32 cells), varying by up to 29 points across draws of the questions. The cause is the target, not the means -- with the means from 10 questions but the target from 3 formats $\times$ 200 questions, it gains as much as the full build ($16.9$ vs. $17.0$, 24 cells). As such, \textbf{a target averaged over few questions is too noisy to apply at six layers}. A target from 3 formats $\times$ 25, 50 and 100 questions raises the worst-format gain to $11.6$, $12.4$ and $13.4$ (MCQA) and $6.5$, $9.2$ and $10.4$ (classification), which from 50 questions is level with the cheap one-layer build (at 100 questions, the difference is not significant on either task). However, it beats the full sequential build in only 3 out of 48 and 5 out of 32 cells.

\begin{figure*}[t]
\centering
\includegraphics[width=\textwidth]{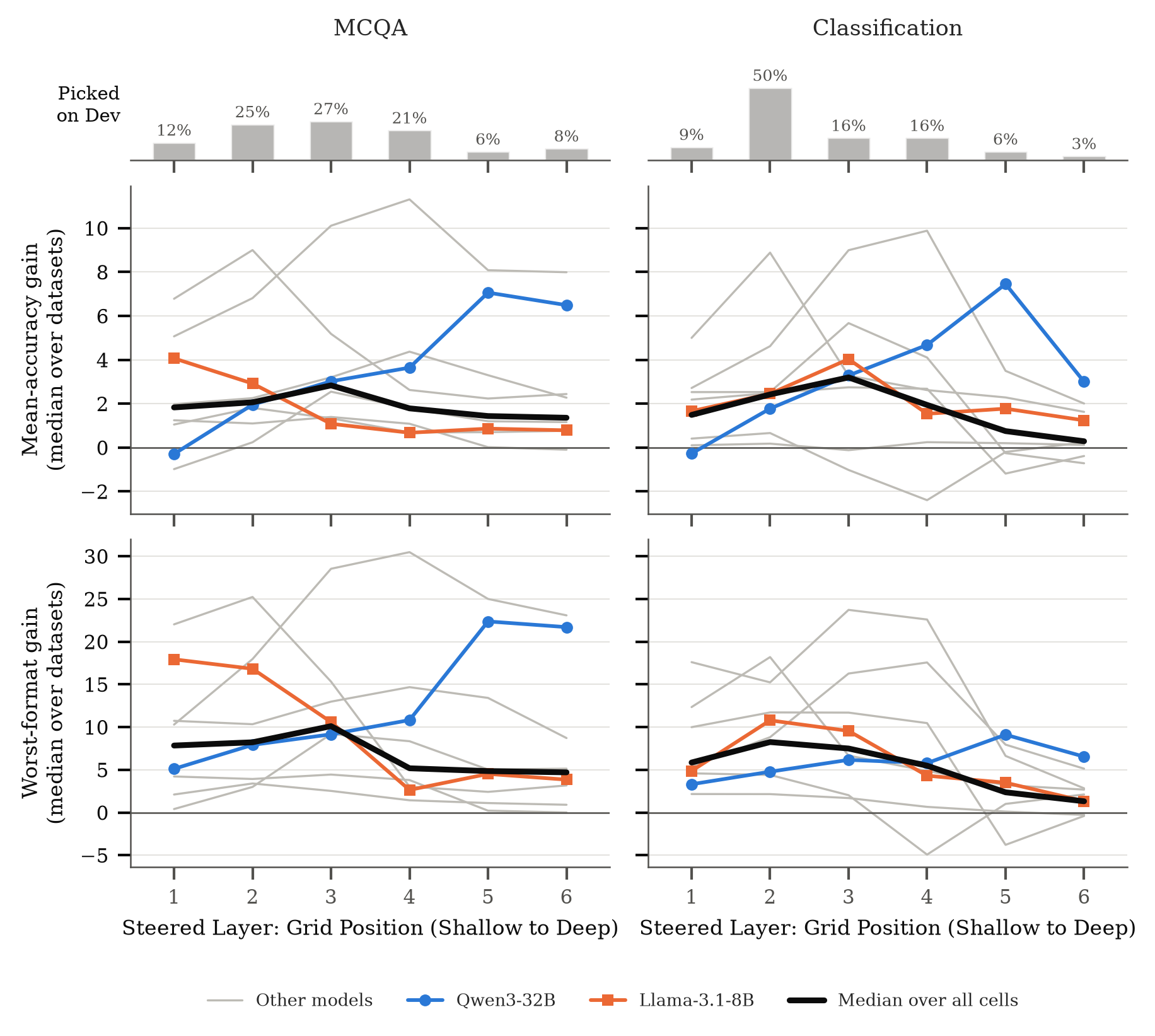}
\caption{Gain of ShotAlign in mean accuracy across formats (middle) and in worst-format accuracy (bottom) at each of the six grid layers, shallow to deep (median over datasets per model; grey: the other six models; black: median over all cells). Bars above: how often selection on dev picks each layer. The best layer differs between models, from shallow for Llama-3.1-8B to deep for Qwen3-32B on MCQA.}
\label{fig:layer-choice}
\end{figure*}

\textbf{Steering more positions than the last token adds little or hurts.} Adding the vector of ShotAlign also to the second-to-last token, with 1 or 2 tokens chosen on dev, changes little. On TREC, it raises the mean worst-format accuracy only from 63.0 to 63.5 (better in 4 of 8 cells and worse in the other 4 by at most 0.5 points), and it stays below LTV in all 8 cells (69.3). On CommonsenseQA, it changes little as well. However, more tokens hurt -- 16 tokens give $6.4$ on the worst TREC format (against $8.4$ with the last token only), and the vector at every position lowers the worst format ($-6.8$ on TREC, $-4.0$ on CommonsenseQA). Similarly, a per-input strength along $v_f$, fitted without labels to the own few-shot shift of each question, stays at the constant (gated strength in Table~\ref{tab:ablations}).

\textbf{ShotAlign depends much less on the choice of demonstrations than the few-shot prompt.} We ablate the demonstrations and the strength per dataset, on CommonsenseQA, ARC, ISEAR and TREC.
The demonstrations that build the target are drawn from the labelled build split and rendered in the format of each variant, and the target averages the build questions that are not demonstrations. With 1, 2 or 4 demonstrations per class, the median gains stay within 0.4 points of each other on CommonsenseQA and ARC, within 2.0 on ISEAR and within 0.5 on TREC, with no consistent direction (on TREC, the build split has only 3 \textit{abbreviation} questions, so 4 per class gives 3 for that class). To check whether the choice of demonstrations matters, we draw 2 demonstrations per class at random 3 times (seeds 1--3) and evaluate both ShotAlign and the few-shot prompt with each draw. Over the original demonstrations and the 3 draws, the worst-format accuracy of ShotAlign varies by a median of 0.2 (CommonsenseQA), 0.2 (ARC), 0.9 (ISEAR) and 2.0 points (TREC), against 1.0, 0.5, 2.2 and 6.6 points for the few-shot prompt, and by at most 0.7 points on MCQA, against 3.7 for the few-shot prompt. ShotAlign varies less in 30 out of 32 cells, the exceptions being Qwen3-8B on ISEAR (5.3 vs. 2.9 points) and Qwen3-32B on ARC (0.7 vs. 0.3 points). Over all cells, its worst-format accuracy varies by a median of $0.3$ (MCQA) and $0.8$ points (classification), against $1.0$ and $3.9$ for the few-shot prompt. As such, \textbf{averaging the target over 20 formats and the build questions makes ShotAlign much less dependent on the demonstrations than the few-shot prompt}. In addition, a strength other than 1 is worse on the worst format in most cells on all four datasets. Smaller strengths leave part of the shift, while larger ones overshoot, which on classification drops the worst format below Base (strength 2 in 4 of 8 ISEAR and 7 of 8 TREC cells). Over all 80 cells (Table~\ref{tab:ablations-main}), strength 1 is better on the worst format than strength 0.5 in 47 of 48 MCQA and 30 of 32 classification cells and than strength 2 in 44 of 48 and 30 of 32 cells, and strength 2 also drops the worst format below Base in 2 of 8 MNLI and 2 of 8 SST-2 cells. Finally, the cheap build depends little on its random draws in the median. Over 3 draws of the build questions, the target formats and the dev questions (seeds 0--2, all 80 cells), its median gain ranges from $3.8$ to $4.0$ in mean accuracy and from $13.2$ to $13.9$ on the worst format on MCQA, and from $3.0$ to $3.6$ and from $11.1$ to $12.0$ on classification. In a single cell, however, the worst-format gain varies across the draws by a median of $1.3$ (MCQA) and $2.2$ (classification) points, and by up to $14$ points, mostly because a different layer is chosen (the same layer in all three draws in only 29 of the 80 cells).

To summarise: 1) \textit{ShotAlign removes most of the format sensitivity, and built cheaply it costs under twice zero-shot answering, but the few-shot prompt still adds more mean accuracy}; 2) \textit{\textbf{both the few-shot shift and MeanAlign are needed}}; and 3) \textit{a target pooled over at least 3 formats, a layer selected on dev and a single last-position shift are what matter, while whose demonstrations build the target, input-dependent strength, extra positions and early layers add little or hurt}.

\subsection{Layer Choice}\label{sec:layer-choice}
In this section, we analyse how the choice of the layer affects the one-layer form of ShotAlign. The gain at each layer of the grid is presented in Figure~\ref{fig:layer-choice}.

\textbf{For the one-layer form, the layer matters, and the best layer differs between models.} With a fixed middle layer, one-layer ShotAlign gains $2.8$ (MCQA) and $3.2$ (classification) in mean accuracy and $10.1$ and $7.5$ on the worst format. Selecting the layer on dev gives $4.2$ and $3.4$ in mean accuracy and $15.6$ and $11.7$ on the worst format, which is close to the best layer chosen on test ($4.3$ and $3.5$, and the same on the worst format). Dev selection picks the test-optimal layer in 85\% of MCQA and 69\% of classification cells, and choosing the layer on the dev formats of the other templates gives the same medians. For the rows with 50 and 10 dev questions in Table~\ref{tab:ablations-main}, we repeat the layer choice of the full build on 5 random subsets of that many dev questions (in all formats), average the test gain at the chosen layer over the subsets per cell and report the median over cells. In addition, we test a label-free rule, which needs no dev labels and picks the grid layer where the pooled few-shot mean and the pooled zero-shot mean of the template point in the most different directions (largest cosine distance, averaged over templates). It gives $3.2$ and $2.6$ in mean accuracy and $12.2$ and $9.4$ on the worst format. Dev selection picks the second to fourth of the six grid layers in 35 of 48 MCQA cells, and the second layer in half of the classification cells (16 out of 32). Sequential ShotAlign avoids this choice by steering at all six layers, but at a higher build cost.

\subsection{Model Size}\label{app:noise-size}
In this section, our goal is to analyse how the effect of ShotAlign depends on the size of the model.

\textbf{The gain of ShotAlign follows the model's base spread, not its size.} In Table~\ref{tab:per-model}, we present the per-model gains of ShotAlign. Over the 8 models, the Spearman correlation between the median worst-format gain and the median base spread is 1.00 (MCQA) and 0.98 (classification) for the full build. On the other hand, the correlation of the full build's gain with size is only $-0.12$ and $-0.17$. For example, within Qwen3, the MCQA gain of the full build is $8.3$, $29.7$, $14.7$ and $22.4$ points at 4B, 8B, 14B and 32B, i.e., it does not grow or fall monotonically with size. In addition, the two least sensitive models, Ministral-3-8B and Gemma-3-12B, gain the least.

\begin{table*}[t]
\centering
\footnotesize
\resizebox{\textwidth}{!}{%
\begin{tabular}{lrrrrrrrrrrrr}
\toprule
 & \multicolumn{6}{c}{\textbf{MCQA}} & \multicolumn{6}{c}{\textbf{Classification}} \\
\cmidrule(lr){2-7}\cmidrule(lr){8-13}
\textbf{Model} & \textbf{Spread} & \textbf{Gain} & \textbf{Removed} & \textbf{Few-shot} & \textbf{Mean} & \textbf{Rem.} & \textbf{Spread} & \textbf{Gain} & \textbf{Removed} & \textbf{Few-shot} & \textbf{Mean} & \textbf{Rem.} \\
\midrule
Llama-3.2-3B & 32.3 & +25.2 & 73\% & 99\% & +9.0 & 6.3 & 26.3 & +18.2 & 66\% & 63\% & +8.9 & 8.8 \\
Qwen3-4B & 11.9 & +8.3 & 74\% & 76\% & +2.5 & 3.0 & 13.9 & +11.7 & 74\% & 76\% & +2.7 & 3.7 \\
Llama-3.1-8B & 20.8 & +17.9 & 75\% & 87\% & +4.1 & 4.8 & 15.7 & +10.8 & 54\% & 60\% & +2.5 & 7.4 \\
Qwen3-8B & 34.7 & +29.7 & 88\% & 89\% & +11.6 & 3.6 & 28.0 & +24.1 & 80\% & 78\% & +6.3 & 5.8 \\
Ministral-3-8B & 5.7 & +3.4 & 53\% & 47\% & +1.8 & 2.9 & 11.6 & +5.7 & 56\% & 28\% & +0.7 & 4.4 \\
Gemma-3-12B & 7.3 & +4.4 & 59\% & 89\% & +1.4 & 3.2 & 7.3 & +2.1 & 49\% & 36\% & +0.4 & 4.0 \\
Qwen3-14B & 15.4 & +14.7 & 90\% & 88\% & +4.2 & 1.8 & 17.4 & +17.6 & 80\% & 82\% & +9.9 & 3.4 \\
Qwen3-32B & 24.5 & +22.4 & 85\% & 86\% & +6.9 & 3.5 & 16.0 & +14.3 & 60\% & 70\% & +8.7 & 5.4 \\
\midrule
Spearman with size & $-$0.12 & $-$0.12 & $+$0.41 & $-$0.12 & $-$0.10 & $-$0.41 & $-$0.12 & $-$0.17 & $-$0.07 & $+$0.15 & $+$0.07 & $-$0.41 \\
\bottomrule
\end{tabular}}
\caption{Per model, ordered by size, medians over the model's cells (6 MCQA and 4 classification datasets) for the full build of ShotAlign: the base format spread (Spread), the worst-format gain (Gain), the share of the base spread it removes (Removed), its worst-format gain as a share of the few-shot prompt's (Few-shot), its gain in mean accuracy (Mean, points) and the spread that remains (Rem., points). Last row: Spearman correlation of the per-model medians with model size (8 models, none significant). \textbf{The models with the largest base spread gain the most, while the effect relative to the base spread does not depend on size.}}
\label{tab:per-model}\label{tab:size-effect}
\end{table*}

\paragraph{Effect relative to sensitivity.} As the worst-format gain grows with the base spread, we also measure how well ShotAlign works relative to how much there is to fix. For this purpose, we use the share of the format spread it removes (1 minus the spread after ShotAlign over the base spread), the share of the few-shot prompt's worst-format gain it recovers, its mean gain and the spread that remains. The results are presented in Table~\ref{tab:size-effect}.

\textbf{Relative to how much there is to fix, the effect of ShotAlign shows no relation to model size between 3B and 32B.} Over the 8 models, the Spearman correlation with size is $+0.41$ (MCQA) and $-0.07$ (classification) for the share of the spread removed, $-0.12$ and $+0.15$ for the share of the few-shot gain, and $-0.10$ and $+0.07$ for the mean gain, none of them significant (with 8 models, only a correlation above $0.74$ in absolute value would be). Within Qwen3, the share removed is 74\%, 88\%, 90\% and 85\% on MCQA and 74\%, 80\%, 80\% and 60\% on classification at 4B, 8B, 14B and 32B. Instead, the share removed follows the base spread (Spearman 0.60 and 0.71). In addition, the two least sensitive models, Ministral-3-8B and Gemma-3-12B, benefit the least, with $49$--$59\%$ of their spread removed and a mean gain of only $0.7$ and $0.4$ on classification. Larger models are left with slightly less spread (Spearman $-0.41$ on both tasks), although this relation is weak.

\section{Full Results}\label{app:full-results}
In this Appendix, we present the full results of the format experiment. Table~\ref{tab:all-metrics} gives the worst-format accuracy, the mean accuracy, the spread and the standard deviation across formats of each method, on the cells and builds of Table~\ref{tab:main-results}. In addition, we give the mean accuracy across formats (Tables~\ref{tab:mean-mcqa} and~\ref{tab:mean-cls}) and the worst-format accuracy (Tables~\ref{tab:worst-mcqa} and~\ref{tab:worst-cls}) of the main methods per model and dataset, with the full, cheap and sequential builds of ShotAlign.

\begin{table*}[t]
\centering
\footnotesize
\setlength{\tabcolsep}{3.5pt}
\begin{tabular}{lrrrrrrrr}
\toprule
 & \multicolumn{4}{c}{\textbf{MCQA}} & \multicolumn{4}{c}{\textbf{Classification}} \\
\cmidrule(lr){2-5}\cmidrule(lr){6-9}
\textbf{Method} & \textbf{Worst}$\uparrow$ & \textbf{Mean}$\uparrow$ & \textbf{Spread}$\downarrow$ & \textbf{Std}$\downarrow$ & \textbf{Worst}$\uparrow$ & \textbf{Mean}$\uparrow$ & \textbf{Spread}$\downarrow$ & \textbf{Std}$\downarrow$ \\
\midrule
Base (no steering) & 60.3 & 73.1 & 17.4 & 4.2 & 59.2 & 67.7 & 16.0 & 4.3 \\
ShotAlign, full build & 76.1 & 78.8 & 3.5 & 0.9 & 69.3 & 72.2 & 5.4 & 1.3 \\
ShotAlign, cheap build & 75.4 & 78.8 & 3.9 & 1.0 & 69.2 & 72.2 & 7.2 & 1.7 \\
ShotAlign, sequential & 77.8 & 79.3 & 2.8 & 0.8 & 71.0 & 73.5 & 3.4 & 0.9 \\
MeanAlign & 69.4 & 74.9 & 6.5 & 1.7 & 65.9 & 68.9 & 7.5 & 2.1 \\
Few-shot prompt & 79.9 & 82.0 & 2.3 & 0.6 & 78.0 & 79.5 & 2.6 & 0.7 \\
F2C & 76.4 & 79.1 & 2.9 & 0.7 & 70.5 & 73.4 & 3.2 & 0.8 \\
Ensemble, 20 formats & 77.3 & 77.3 & 0.0 & 0.0 & 70.5 & 70.5 & 0.0 & 0.0 \\
Ensemble, 5 formats & 73.5 & 76.6 & 4.3 & 1.1 & 68.1 & 70.1 & 5.0 & 1.4 \\
LTV & 70.8 & 77.3 & 7.6 & 1.9 & 72.1 & 74.8 & 5.5 & 1.3 \\
I2CL & 61.1 & 66.1 & 6.9 & 1.8 & 55.2 & 64.5 & 12.5 & 3.2 \\
Batch Calibration & 67.7 & 76.3 & 8.9 & 2.2 & 64.8 & 69.8 & 8.1 & 2.1 \\
Contextual calibration & 61.5 & 72.5 & 15.7 & 3.9 & 59.2 & 67.0 & 16.8 & 4.5 \\
PriDe (MCQA only) & 67.7 & 76.0 & 9.1 & 2.2 & -- & -- & -- & -- \\
Instruction Vector & 55.2 & 71.8 & 17.6 & 4.4 & 59.2 & 67.8 & 16.6 & 4.4 \\
Label-shift control & 64.6 & 74.6 & 11.6 & 2.7 & 61.5 & 68.3 & 12.6 & 3.3 \\
\bottomrule
\end{tabular}
\caption{Median over cells of the worst-format accuracy, mean accuracy, spread (best minus worst format) and standard deviation across the 20 formats of a template, in \%, on the cells of Table~\ref{tab:main-results} (48 MCQA, 32 classification). In the 5 cells where its dev selection kept no layer, the Instruction Vector is the unsteered prompt. The medians of per-cell changes over Base are in Table~\ref{tab:main-results}, and the median of a method is not the base median plus its median change. The spread and the standard deviation rank the methods almost identically (across cells, the base spread and standard deviation correlate at 0.985). As the 20-format ensemble gives every format the same prediction, its spread is zero.}
\label{tab:all-metrics}
\end{table*}

\begin{table*}[p]
\centering
\footnotesize
\setlength{\tabcolsep}{4pt}
\begin{tabular}{lrrrrrrrrrrrr}
\toprule
 & & \multicolumn{3}{c}{\textbf{ShotAlign}} & & & & & & & & \\
\cmidrule(lr){3-5}
\textbf{Dataset} & \textbf{Base} & \textbf{Full} & \textbf{Cheap} & \textbf{Seq.} & \textbf{MeanA.} & \textbf{Few-shot} & \textbf{F2C} & \textbf{LTV} & \textbf{I2CL} & \textbf{CC} & \textbf{BC} & \textbf{Ens.\,20} \\
\midrule
\multicolumn{13}{l}{\textit{Llama-3.2-3B}} \\
CQA & 57.4 & 64.2 & 63.9 & 64.7 & 60.6 & 69.9 & 68.9 & 61.8 & 53.3 & 56.9 & 61.9 & 64.8 \\
MMLU & 54.3 & 63.8 & 63.3 & 63.1 & 56.8 & 61.8 & 58.6 & 54.2 & 46.2 & 53.4 & 56.6 & 59.3 \\
ARC & 62.1 & 72.3 & 72.2 & 72.6 & 64.7 & 73.7 & 70.8 & 66.7 & 55.3 & 61.3 & 66.8 & 68.5 \\
MMLU-Pro & 22.3 & 26.3 & 26.4 & 25.9 & 23.8 & 27.1 & 26.5 & 23.6 & 19.0 & 22.3 & 23.8 & 23.9 \\
OBQA & 57.6 & 69.7 & 68.2 & 68.8 & 60.5 & 73.1 & 70.2 & 61.3 & 57.2 & 56.2 & 62.6 & 65.2 \\
PIQA & 67.3 & 75.8 & 75.8 & 75.6 & 68.2 & 75.3 & 67.8 & 70.0 & 62.2 & 67.1 & 69.5 & 73.5 \\
\midrule
\multicolumn{13}{l}{\textit{Qwen3-4B}} \\
CQA & 75.7 & 76.2 & 76.0 & 76.7 & 76.6 & 80.8 & 78.2 & 77.0 & 69.5 & 75.6 & 76.8 & 77.9 \\
MMLU & 69.3 & 71.2 & 71.0 & 71.3 & 69.9 & 73.6 & 71.7 & 71.3 & 61.2 & 69.8 & 70.5 & 71.2 \\
ARC & 86.8 & 89.1 & 89.0 & 89.2 & 87.5 & 90.4 & 89.0 & 88.1 & 83.1 & 87.3 & 88.0 & 88.0 \\
MMLU-Pro & 38.6 & 42.4 & 42.0 & 42.5 & 39.8 & 42.9 & 40.8 & 40.0 & 32.7 & 39.8 & 40.6 & 40.5 \\
OBQA & 77.7 & 82.1 & 81.9 & 81.5 & 78.7 & 85.9 & 82.5 & 79.5 & 74.7 & 78.1 & 79.7 & 80.4 \\
PIQA & 79.7 & 82.4 & 81.8 & 82.2 & 80.9 & 84.1 & 80.9 & 80.7 & 81.0 & 71.7 & 80.9 & 83.0 \\
\midrule
\multicolumn{13}{l}{\textit{Llama-3.1-8B}} \\
CQA & 69.6 & 72.5 & 72.3 & 71.2 & 71.2 & 76.5 & 74.8 & 70.3 & 63.3 & 67.6 & 70.8 & 73.3 \\
MMLU & 64.9 & 69.2 & 68.9 & 69.2 & 66.0 & 70.8 & 70.0 & 65.9 & 60.0 & 63.9 & 65.6 & 69.5 \\
ARC & 77.4 & 81.2 & 81.2 & 80.4 & 79.3 & 82.7 & 81.5 & 78.1 & 72.4 & 75.0 & 78.1 & 81.4 \\
MMLU-Pro & 35.5 & 37.9 & 37.9 & 36.2 & 36.6 & 38.0 & 38.4 & 35.8 & 29.1 & 33.8 & 35.5 & 38.7 \\
OBQA & 73.2 & 78.7 & 78.7 & 77.6 & 75.7 & 81.8 & 79.9 & 73.7 & 66.1 & 70.3 & 74.4 & 79.3 \\
PIQA & 77.0 & 81.6 & 80.7 & 82.4 & 79.5 & 82.1 & 84.7 & 78.4 & 77.4 & 72.5 & 78.4 & 81.8 \\
\midrule
\multicolumn{13}{l}{\textit{Qwen3-8B}} \\
CQA & 69.1 & 79.9 & 79.7 & 79.6 & 74.1 & 82.5 & 81.6 & 77.0 & 72.9 & 71.8 & 76.1 & 76.1 \\
MMLU & 64.7 & 71.9 & 71.9 & 71.9 & 67.0 & 75.8 & 73.4 & 69.8 & 66.1 & 67.3 & 69.1 & 69.3 \\
ARC & 80.2 & 90.4 & 89.5 & 90.0 & 83.6 & 92.0 & 90.7 & 88.7 & 86.5 & 84.9 & 87.5 & 86.5 \\
MMLU-Pro & 33.5 & 45.9 & 46.3 & 46.9 & 37.1 & 47.8 & 47.5 & 39.5 & 36.4 & 37.7 & 40.2 & 36.4 \\
OBQA & 68.5 & 81.6 & 81.1 & 81.4 & 74.1 & 86.0 & 83.8 & 77.5 & 77.3 & 73.0 & 76.6 & 75.4 \\
PIQA & 67.1 & 81.2 & 80.5 & 84.8 & 70.2 & 86.3 & 66.9 & 79.8 & 78.6 & 67.1 & 76.1 & 68.3 \\
\midrule
\multicolumn{13}{l}{\textit{Ministral-3-8B}} \\
CQA & 73.1 & 74.9 & 74.9 & 75.5 & 73.7 & 79.2 & 75.7 & 73.8 & 63.4 & 73.0 & 73.7 & 74.5 \\
MMLU & 70.9 & 72.5 & 72.0 & 73.4 & 71.5 & 76.7 & 71.4 & 72.8 & 64.2 & 71.4 & 72.3 & 71.7 \\
ARC & 88.9 & 90.7 & 90.7 & 90.9 & 89.1 & 91.7 & 89.1 & 89.2 & 82.9 & 89.0 & 89.1 & 90.0 \\
MMLU-Pro & 47.8 & 49.9 & 49.9 & 50.4 & 47.9 & 53.7 & 48.1 & 46.9 & 34.5 & 47.5 & 47.9 & 48.7 \\
OBQA & 80.8 & 82.8 & 82.8 & 83.5 & 81.7 & 87.6 & 81.8 & 81.8 & 74.7 & 80.7 & 81.3 & 83.1 \\
PIQA & 81.7 & 83.5 & 83.7 & 82.2 & 82.2 & 84.7 & 85.2 & 80.8 & 78.0 & 81.6 & 82.4 & 84.0 \\
\midrule
\multicolumn{13}{l}{\textit{Gemma-3-12B}} \\
CQA & 76.5 & 78.0 & 77.9 & 77.7 & 76.9 & 80.5 & 78.3 & 76.8 & 19.6 & 76.1 & 76.6 & 77.8 \\
MMLU & 70.7 & 71.9 & 71.9 & 72.6 & 71.1 & 71.7 & 73.2 & 70.6 & 23.0 & 70.6 & 71.0 & 72.1 \\
ARC & 88.1 & 89.4 & 89.1 & 90.3 & 88.5 & 89.7 & 89.7 & 88.5 & 25.8 & 88.3 & 88.4 & 89.5 \\
MMLU-Pro & 44.9 & 46.1 & 45.6 & 45.8 & 45.1 & 46.6 & 45.8 & 44.8 & 10.0 & 45.1 & 45.1 & 45.7 \\
OBQA & 81.2 & 83.2 & 83.0 & 83.7 & 81.8 & 87.4 & 84.6 & 81.8 & 26.8 & 80.9 & 81.6 & 83.8 \\
PIQA & 83.9 & 86.3 & 86.1 & 86.5 & 85.3 & 86.9 & 87.0 & 85.1 & 49.2 & 80.9 & 84.3 & 86.3 \\
\midrule
\multicolumn{13}{l}{\textit{Qwen3-14B}} \\
CQA & 78.4 & 82.5 & 81.7 & 83.1 & 80.1 & 84.5 & 79.9 & 80.3 & 76.0 & 75.5 & 79.5 & 81.2 \\
MMLU & 74.1 & 78.0 & 77.5 & 79.0 & 76.3 & 80.9 & 77.5 & 77.7 & 70.8 & 72.5 & 76.1 & 77.6 \\
ARC & 89.0 & 92.3 & 92.0 & 92.4 & 91.0 & 93.0 & 92.4 & 91.1 & 87.9 & 87.8 & 90.8 & 91.8 \\
MMLU-Pro & 43.7 & 53.5 & 53.5 & 53.4 & 45.8 & 55.6 & 53.1 & 48.7 & 41.1 & 45.8 & 48.8 & 47.9 \\
OBQA & 82.1 & 86.7 & 86.4 & 86.7 & 84.4 & 89.9 & 87.2 & 84.5 & 83.1 & 78.3 & 83.4 & 85.1 \\
PIQA & 83.7 & 88.1 & 85.8 & 87.7 & 85.0 & 88.5 & 87.9 & 86.2 & 76.1 & 79.2 & 86.4 & 86.8 \\
\midrule
\multicolumn{13}{l}{\textit{Qwen3-32B}} \\
CQA & 78.2 & 84.8 & 83.5 & 85.9 & 80.5 & 87.6 & 85.8 & 83.6 & 78.0 & 80.7 & 82.5 & 83.5 \\
MMLU & 71.7 & 79.0 & 78.8 & 80.1 & 73.2 & 83.8 & 80.9 & 78.8 & 72.4 & 74.7 & 76.5 & 77.1 \\
ARC & 86.9 & 93.2 & 93.3 & 94.4 & 89.3 & 95.0 & 94.5 & 93.0 & 90.2 & 90.7 & 92.0 & 91.9 \\
MMLU-Pro & 50.2 & 58.9 & 58.8 & 58.7 & 51.7 & 60.0 & 59.1 & 53.4 & 42.2 & 51.1 & 53.6 & 54.5 \\
OBQA & 79.6 & 88.9 & 88.8 & 90.1 & 81.9 & 93.3 & 90.1 & 86.4 & 81.6 & 81.1 & 84.6 & 86.5 \\
PIQA & 83.2 & 89.6 & 87.5 & 90.0 & 84.5 & 91.8 & 91.0 & 86.6 & 86.2 & 84.2 & 87.0 & 87.2 \\
\bottomrule
\end{tabular}
\caption{Mean accuracy (\%) across the 20 formats of a held-out template per model and dataset for multiple-choice QA, averaged over the cell's four templates. Full, Cheap, Seq.: ShotAlign (one-layer full build, one-layer cheap build and sequential). MeanA.: MeanAlign, the per-format correction alone, at its own dev-selected layer. CC: contextual calibration. BC: Batch Calibration on the test batch. Ens.\,20: ensemble of all 20 formats.}
\label{tab:mean-mcqa}
\end{table*}

\begin{table*}[p]
\centering
\footnotesize
\setlength{\tabcolsep}{4pt}
\begin{tabular}{lrrrrrrrrrrrr}
\toprule
 & & \multicolumn{3}{c}{\textbf{ShotAlign}} & & & & & & & & \\
\cmidrule(lr){3-5}
\textbf{Dataset} & \textbf{Base} & \textbf{Full} & \textbf{Cheap} & \textbf{Seq.} & \textbf{MeanA.} & \textbf{Few-shot} & \textbf{F2C} & \textbf{LTV} & \textbf{I2CL} & \textbf{CC} & \textbf{BC} & \textbf{Ens.\,20} \\
\midrule
\multicolumn{13}{l}{\textit{Llama-3.2-3B}} \\
SST-2 & 79.7 & 87.3 & 87.1 & 90.4 & 82.7 & 94.0 & 89.2 & 89.4 & 79.7 & 75.2 & 86.0 & 85.9 \\
ISEAR & 50.0 & 67.0 & 66.4 & 65.7 & 53.2 & 66.5 & 66.0 & 58.7 & 53.5 & 47.8 & 58.0 & 58.9 \\
TREC & 54.7 & 57.8 & 56.3 & 57.1 & 57.2 & 72.0 & 55.1 & 64.4 & 45.9 & 56.0 & 52.7 & 57.1 \\
MNLI & 45.1 & 55.3 & 55.2 & 57.0 & 43.4 & 65.9 & 43.6 & 60.8 & 41.9 & 42.4 & 54.6 & 48.2 \\
\midrule
\multicolumn{13}{l}{\textit{Qwen3-4B}} \\
SST-2 & 90.8 & 93.2 & 93.2 & 93.2 & 91.8 & 94.9 & 93.7 & 93.5 & 88.7 & 91.5 & 93.0 & 92.7 \\
ISEAR & 63.7 & 66.8 & 65.5 & 67.1 & 65.2 & 70.8 & 67.2 & 67.2 & 65.8 & 65.2 & 66.3 & 66.2 \\
TREC & 62.8 & 72.6 & 72.9 & 73.4 & 66.2 & 77.7 & 76.1 & 74.8 & 54.2 & 62.2 & 65.8 & 69.8 \\
MNLI & 83.4 & 85.2 & 84.4 & 84.3 & 84.7 & 84.9 & 86.1 & 84.8 & 80.2 & 81.4 & 84.3 & 85.6 \\
\midrule
\multicolumn{13}{l}{\textit{Llama-3.1-8B}} \\
SST-2 & 89.3 & 91.6 & 92.6 & 92.7 & 91.6 & 95.3 & 94.5 & 93.2 & 78.5 & 89.2 & 91.8 & 92.3 \\
ISEAR & 60.7 & 69.6 & 69.5 & 69.8 & 62.9 & 72.0 & 69.8 & 67.1 & 63.5 & 59.1 & 65.2 & 65.3 \\
TREC & 64.0 & 66.6 & 66.4 & 66.8 & 65.6 & 74.7 & 64.0 & 69.0 & 56.3 & 63.7 & 59.9 & 65.3 \\
MNLI & 64.4 & 66.7 & 65.9 & 70.7 & 64.9 & 76.3 & 65.0 & 71.7 & 51.8 & 60.8 & 66.4 & 68.0 \\
\midrule
\multicolumn{13}{l}{\textit{Qwen3-8B}} \\
SST-2 & 88.7 & 94.2 & 93.9 & 94.4 & 93.6 & 95.2 & 94.3 & 94.1 & 89.0 & 89.2 & 92.0 & 94.3 \\
ISEAR & 57.1 & 67.6 & 65.3 & 68.5 & 59.6 & 73.2 & 61.1 & 66.5 & 65.7 & 60.4 & 64.0 & 59.1 \\
TREC & 61.1 & 67.9 & 66.8 & 74.4 & 63.3 & 79.1 & 72.8 & 74.2 & 57.3 & 64.3 & 62.5 & 64.0 \\
MNLI & 78.7 & 84.4 & 84.7 & 83.5 & 82.0 & 84.8 & 85.5 & 83.7 & 78.7 & 74.5 & 82.4 & 83.5 \\
\midrule
\multicolumn{13}{l}{\textit{Ministral-3-8B}} \\
SST-2 & 92.0 & 92.1 & 92.2 & 92.1 & 92.1 & 94.6 & 93.0 & 92.7 & 78.2 & 90.6 & 92.4 & 92.5 \\
ISEAR & 68.8 & 71.3 & 71.2 & 72.6 & 69.5 & 73.7 & 71.0 & 70.7 & 64.5 & 68.0 & 68.7 & 70.2 \\
TREC & 63.8 & 65.0 & 64.7 & 68.9 & 64.0 & 80.8 & 64.6 & 75.8 & 64.0 & 64.4 & 61.0 & 65.8 \\
MNLI & 66.6 & 65.7 & 65.1 & 68.5 & 68.3 & 79.9 & 68.2 & 72.4 & 54.2 & 65.4 & 71.3 & 69.9 \\
\midrule
\multicolumn{13}{l}{\textit{Gemma-3-12B}} \\
SST-2 & 93.3 & 93.3 & 93.2 & 93.2 & 93.3 & 95.5 & 94.2 & 94.0 & 50.4 & 93.2 & 93.4 & 93.4 \\
ISEAR & 70.3 & 70.8 & 70.4 & 71.7 & 70.7 & 73.6 & 70.7 & 71.3 & 14.2 & 70.4 & 70.8 & 71.3 \\
TREC & 73.3 & 74.3 & 74.6 & 73.7 & 74.6 & 79.0 & 73.9 & 74.7 & 21.5 & 72.9 & 72.7 & 74.7 \\
MNLI & 79.4 & 79.6 & 79.6 & 80.5 & 79.4 & 84.1 & 81.6 & 81.4 & 33.5 & 78.5 & 79.1 & 80.9 \\
\midrule
\multicolumn{13}{l}{\textit{Qwen3-14B}} \\
SST-2 & 79.9 & 93.2 & 93.3 & 93.3 & 81.0 & 95.5 & 92.6 & 93.6 & 89.0 & 84.8 & 93.3 & 82.5 \\
ISEAR & 57.8 & 69.2 & 68.9 & 70.9 & 59.2 & 72.7 & 64.8 & 69.5 & 64.5 & 59.5 & 66.5 & 59.3 \\
TREC & 66.6 & 69.2 & 69.6 & 63.1 & 67.3 & 78.8 & 69.9 & 72.4 & 63.9 & 65.9 & 66.3 & 69.6 \\
MNLI & 76.5 & 84.8 & 83.6 & 86.2 & 77.1 & 86.9 & 78.2 & 85.9 & 77.8 & 75.9 & 85.5 & 76.5 \\
\midrule
\multicolumn{13}{l}{\textit{Qwen3-32B}} \\
SST-2 & 82.8 & 92.6 & 89.5 & 92.5 & 81.4 & 95.6 & 94.4 & 94.6 & 90.7 & 88.6 & 93.9 & 85.1 \\
ISEAR & 62.8 & 71.8 & 71.5 & 69.7 & 63.9 & 72.0 & 71.2 & 68.4 & 64.9 & 66.0 & 67.0 & 65.0 \\
TREC & 66.3 & 74.8 & 76.0 & 74.4 & 67.6 & 84.2 & 77.7 & 77.6 & 69.4 & 65.8 & 65.5 & 70.9 \\
MNLI & 76.4 & 80.1 & 79.8 & 81.0 & 75.5 & 83.6 & 76.2 & 83.5 & 80.3 & 77.3 & 86.1 & 76.9 \\
\bottomrule
\end{tabular}
\caption{Mean accuracy (\%) across the 20 formats of a held-out template per model and dataset for classification, averaged over the cell's four templates. Full, Cheap, Seq.: ShotAlign (one-layer full build, one-layer cheap build and sequential). MeanA.: MeanAlign, the per-format correction alone, at its own dev-selected layer. CC: contextual calibration. BC: Batch Calibration on the test batch. Ens.\,20: ensemble of all 20 formats. }
\label{tab:mean-cls}
\end{table*}

\begin{table*}[p]
\centering
\footnotesize
\setlength{\tabcolsep}{4pt}
\begin{tabular}{lrrrrrrrrrrrr}
\toprule
 & & \multicolumn{3}{c}{\textbf{ShotAlign}} & & & & & & & & \\
\cmidrule(lr){3-5}
\textbf{Dataset} & \textbf{Base} & \textbf{Full} & \textbf{Cheap} & \textbf{Seq.} & \textbf{MeanA.} & \textbf{Few-shot} & \textbf{F2C} & \textbf{LTV} & \textbf{I2CL} & \textbf{CC} & \textbf{BC} & \textbf{Ens.\,20} \\
\midrule
\multicolumn{13}{l}{\textit{Llama-3.2-3B}} \\
CQA & 30.9 & 56.9 & 56.3 & 56.7 & 45.6 & 58.3 & 66.2 & 37.8 & 29.6 & 31.3 & 36.9 & 64.8 \\
MMLU & 35.3 & 59.8 & 59.5 & 59.0 & 51.3 & 58.3 & 56.5 & 38.8 & 31.4 & 36.3 & 38.2 & 59.3 \\
ARC & 40.1 & 69.4 & 69.2 & 68.6 & 59.1 & 69.0 & 67.6 & 43.6 & 34.2 & 38.9 & 44.2 & 68.5 \\
MMLU-Pro & 13.8 & 24.1 & 24.1 & 23.1 & 20.3 & 24.4 & 24.4 & 16.7 & 13.5 & 12.9 & 16.6 & 23.9 \\
OBQA & 35.5 & 62.6 & 58.8 & 61.1 & 46.6 & 66.4 & 63.9 & 37.8 & 31.4 & 34.5 & 39.3 & 65.2 \\
PIQA & 54.1 & 73.5 & 73.3 & 73.2 & 61.0 & 72.7 & 54.6 & 57.9 & 54.9 & 53.1 & 57.0 & 73.4 \\
\midrule
\multicolumn{13}{l}{\textit{Qwen3-4B}} \\
CQA & 67.0 & 73.7 & 73.9 & 75.0 & 73.1 & 79.2 & 76.7 & 73.4 & 65.8 & 70.3 & 72.9 & 77.9 \\
MMLU & 63.8 & 69.8 & 69.7 & 70.1 & 67.5 & 72.4 & 70.5 & 68.7 & 54.3 & 66.4 & 67.7 & 71.2 \\
ARC & 81.1 & 88.1 & 88.0 & 88.1 & 85.0 & 89.7 & 88.1 & 86.0 & 81.0 & 83.6 & 85.6 & 88.0 \\
MMLU-Pro & 29.3 & 41.1 & 40.5 & 41.4 & 37.2 & 41.9 & 39.3 & 35.8 & 27.9 & 34.6 & 36.9 & 40.5 \\
OBQA & 66.6 & 80.2 & 79.5 & 79.5 & 74.3 & 85.2 & 80.6 & 72.2 & 70.3 & 68.9 & 72.3 & 80.4 \\
PIQA & 70.3 & 79.9 & 79.9 & 80.9 & 76.4 & 82.7 & 76.0 & 75.3 & 78.5 & 58.0 & 75.2 & 82.9 \\
\midrule
\multicolumn{13}{l}{\textit{Llama-3.1-8B}} \\
CQA & 51.0 & 69.7 & 69.5 & 67.9 & 67.5 & 73.4 & 72.7 & 59.0 & 56.2 & 50.4 & 60.7 & 73.2 \\
MMLU & 50.8 & 66.5 & 66.0 & 66.1 & 62.8 & 69.0 & 68.5 & 56.3 & 54.8 & 50.1 & 55.0 & 69.5 \\
ARC & 60.3 & 79.3 & 79.3 & 79.1 & 76.2 & 81.7 & 79.5 & 64.1 & 60.8 & 55.2 & 65.2 & 81.4 \\
MMLU-Pro & 28.3 & 36.1 & 35.9 & 34.1 & 34.4 & 36.0 & 36.7 & 30.7 & 26.0 & 26.6 & 29.9 & 38.6 \\
OBQA & 51.4 & 74.1 & 73.7 & 73.4 & 68.9 & 78.8 & 76.4 & 55.0 & 50.9 & 47.9 & 54.8 & 79.3 \\
PIQA & 61.8 & 79.0 & 78.3 & 80.8 & 74.9 & 79.9 & 83.4 & 67.4 & 68.9 & 56.9 & 64.0 & 81.8 \\
\midrule
\multicolumn{13}{l}{\textit{Qwen3-8B}} \\
CQA & 37.2 & 77.9 & 77.5 & 78.0 & 60.8 & 81.4 & 80.1 & 71.0 & 69.5 & 57.2 & 67.4 & 76.0 \\
MMLU & 44.8 & 70.2 & 70.2 & 70.5 & 57.8 & 74.3 & 72.1 & 65.1 & 63.2 & 58.5 & 62.0 & 69.3 \\
ARC & 51.7 & 89.4 & 83.4 & 89.1 & 71.2 & 91.2 & 88.8 & 85.1 & 84.3 & 74.8 & 81.3 & 86.5 \\
MMLU-Pro & 18.7 & 44.2 & 44.8 & 45.4 & 28.3 & 46.7 & 46.1 & 29.2 & 32.7 & 27.6 & 31.7 & 36.4 \\
OBQA & 43.9 & 77.8 & 78.8 & 79.6 & 61.5 & 85.4 & 82.5 & 68.5 & 72.3 & 61.0 & 66.3 & 75.4 \\
PIQA & 51.3 & 76.1 & 75.5 & 83.2 & 57.8 & 83.5 & 51.2 & 72.7 & 72.4 & 52.7 & 66.4 & 68.2 \\
\midrule
\multicolumn{13}{l}{\textit{Ministral-3-8B}} \\
CQA & 69.8 & 72.5 & 72.4 & 73.7 & 71.6 & 78.1 & 74.0 & 70.4 & 57.9 & 69.1 & 71.1 & 74.5 \\
MMLU & 68.8 & 71.4 & 70.3 & 72.1 & 69.8 & 75.6 & 70.3 & 70.7 & 61.4 & 68.3 & 69.8 & 71.7 \\
ARC & 86.3 & 89.9 & 89.9 & 89.7 & 87.7 & 91.1 & 87.7 & 87.5 & 79.0 & 86.3 & 87.2 & 90.0 \\
MMLU-Pro & 45.3 & 48.4 & 48.5 & 48.0 & 45.9 & 51.6 & 46.2 & 44.5 & 31.3 & 45.3 & 45.5 & 48.6 \\
OBQA & 76.1 & 80.7 & 80.7 & 81.6 & 78.4 & 86.5 & 78.0 & 77.8 & 68.4 & 74.9 & 77.1 & 83.1 \\
PIQA & 76.7 & 82.1 & 82.1 & 80.7 & 80.3 & 82.6 & 84.1 & 77.1 & 68.6 & 72.3 & 78.9 & 84.0 \\
\midrule
\multicolumn{13}{l}{\textit{Gemma-3-12B}} \\
CQA & 71.5 & 75.9 & 76.2 & 75.8 & 74.5 & 79.0 & 76.4 & 73.0 & 19.6 & 70.3 & 72.3 & 77.8 \\
MMLU & 65.9 & 70.0 & 70.2 & 71.2 & 68.8 & 70.5 & 72.2 & 67.4 & 22.2 & 65.6 & 66.8 & 72.1 \\
ARC & 83.6 & 88.1 & 87.5 & 89.4 & 85.4 & 88.8 & 88.8 & 85.9 & 24.5 & 82.8 & 84.5 & 89.5 \\
MMLU-Pro & 42.9 & 44.9 & 44.3 & 44.8 & 43.5 & 44.8 & 44.4 & 42.9 & 9.3 & 43.1 & 43.2 & 45.7 \\
OBQA & 73.2 & 81.0 & 80.5 & 82.0 & 77.3 & 86.5 & 83.0 & 77.2 & 26.4 & 72.2 & 75.5 & 83.8 \\
PIQA & 74.3 & 84.6 & 83.9 & 85.2 & 82.4 & 85.5 & 85.8 & 81.8 & 47.1 & 70.4 & 78.7 & 86.3 \\
\midrule
\multicolumn{13}{l}{\textit{Qwen3-14B}} \\
CQA & 68.8 & 81.4 & 79.9 & 81.9 & 77.8 & 83.9 & 77.0 & 78.7 & 72.1 & 63.7 & 77.3 & 81.2 \\
MMLU & 65.9 & 76.1 & 75.3 & 77.7 & 73.5 & 80.0 & 75.5 & 74.9 & 68.4 & 62.0 & 73.5 & 77.6 \\
ARC & 77.7 & 91.5 & 91.1 & 91.5 & 88.7 & 92.6 & 91.6 & 89.2 & 86.8 & 73.8 & 88.9 & 91.8 \\
MMLU-Pro & 27.2 & 52.5 & 52.5 & 52.2 & 39.6 & 54.8 & 50.9 & 41.8 & 37.4 & 35.4 & 43.6 & 47.9 \\
OBQA & 67.3 & 85.7 & 84.8 & 85.8 & 81.9 & 89.2 & 85.1 & 79.0 & 78.8 & 63.2 & 77.6 & 85.1 \\
PIQA & 71.8 & 87.3 & 81.1 & 86.9 & 81.8 & 87.3 & 86.9 & 82.4 & 67.2 & 62.6 & 81.7 & 86.8 \\
\midrule
\multicolumn{13}{l}{\textit{Qwen3-32B}} \\
CQA & 63.3 & 82.9 & 74.9 & 84.8 & 71.9 & 86.8 & 84.7 & 80.7 & 74.8 & 72.7 & 78.0 & 83.5 \\
MMLU & 53.0 & 76.7 & 75.7 & 78.9 & 66.5 & 83.0 & 80.0 & 72.2 & 69.2 & 60.3 & 67.6 & 77.1 \\
ARC & 60.3 & 91.5 & 87.7 & 93.5 & 82.7 & 94.5 & 93.9 & 87.4 & 85.3 & 75.4 & 84.4 & 91.9 \\
MMLU-Pro & 36.1 & 57.2 & 57.0 & 57.7 & 43.6 & 59.3 & 58.0 & 45.3 & 37.4 & 41.4 & 45.9 & 54.5 \\
OBQA & 52.7 & 83.8 & 83.7 & 88.8 & 69.0 & 92.9 & 88.6 & 78.5 & 70.1 & 63.8 & 73.2 & 86.5 \\
PIQA & 68.6 & 87.0 & 84.5 & 87.6 & 76.6 & 89.7 & 90.0 & 80.4 & 80.4 & 70.9 & 83.2 & 87.2 \\
\bottomrule
\end{tabular}
\caption{Worst-format accuracy (\%) per model and dataset for multiple-choice QA, i.e., the worst of 20 formats of a held-out template, averaged over the cell's four templates. Full, Cheap, Seq.: ShotAlign (one-layer full build, one-layer cheap build and sequential). MeanA.: MeanAlign, the per-format correction alone, at its own dev-selected layer. CC: contextual calibration. BC: Batch Calibration on the test batch. Ens.\,20: ensemble of all 20 formats.}
\label{tab:worst-mcqa}
\end{table*}

\begin{table*}[p]
\centering
\footnotesize
\setlength{\tabcolsep}{4pt}
\begin{tabular}{lrrrrrrrrrrrr}
\toprule
 & & \multicolumn{3}{c}{\textbf{ShotAlign}} & & & & & & & & \\
\cmidrule(lr){3-5}
\textbf{Dataset} & \textbf{Base} & \textbf{Full} & \textbf{Cheap} & \textbf{Seq.} & \textbf{MeanA.} & \textbf{Few-shot} & \textbf{F2C} & \textbf{LTV} & \textbf{I2CL} & \textbf{CC} & \textbf{BC} & \textbf{Ens.\,20} \\
\midrule
\multicolumn{13}{l}{\textit{Llama-3.2-3B}} \\
SST-2 & 62.0 & 83.0 & 82.1 & 88.8 & 72.0 & 91.6 & 88.3 & 85.4 & 72.4 & 60.5 & 78.2 & 85.9 \\
ISEAR & 31.9 & 62.1 & 61.5 & 62.8 & 40.2 & 51.7 & 64.6 & 45.4 & 27.0 & 29.8 & 45.1 & 58.9 \\
TREC & 38.6 & 46.8 & 44.4 & 49.9 & 51.3 & 67.8 & 39.0 & 58.5 & 27.5 & 43.0 & 47.8 & 57.1 \\
MNLI & 34.5 & 49.9 & 49.6 & 51.2 & 35.4 & 62.5 & 34.2 & 53.7 & 34.6 & 33.9 & 42.4 & 48.1 \\
\midrule
\multicolumn{13}{l}{\textit{Qwen3-4B}} \\
SST-2 & 80.0 & 92.2 & 92.4 & 92.3 & 89.1 & 94.5 & 93.1 & 92.5 & 85.3 & 81.2 & 90.5 & 92.7 \\
ISEAR & 53.2 & 64.0 & 60.7 & 64.8 & 60.6 & 69.4 & 66.1 & 62.0 & 52.9 & 56.0 & 61.7 & 66.2 \\
TREC & 41.2 & 64.4 & 63.9 & 71.1 & 56.6 & 76.3 & 73.0 & 71.5 & 33.0 & 46.7 & 57.7 & 69.8 \\
MNLI & 72.2 & 83.4 & 81.4 & 82.7 & 82.4 & 83.8 & 84.9 & 82.3 & 72.9 & 63.5 & 78.9 & 85.6 \\
\midrule
\multicolumn{13}{l}{\textit{Llama-3.1-8B}} \\
SST-2 & 74.4 & 90.1 & 91.2 & 91.7 & 87.5 & 94.6 & 94.0 & 91.2 & 57.4 & 77.1 & 84.6 & 92.3 \\
ISEAR & 43.5 & 65.2 & 65.6 & 67.5 & 58.4 & 68.7 & 66.2 & 59.9 & 48.1 & 39.1 & 53.4 & 65.3 \\
TREC & 56.0 & 61.9 & 61.0 & 64.5 & 62.6 & 69.9 & 58.0 & 63.5 & 34.9 & 55.3 & 53.9 & 65.3 \\
MNLI & 56.3 & 62.1 & 60.6 & 67.3 & 59.6 & 74.1 & 57.6 & 65.7 & 41.5 & 40.4 & 59.4 & 67.9 \\
\midrule
\multicolumn{13}{l}{\textit{Qwen3-8B}} \\
SST-2 & 63.9 & 92.0 & 91.1 & 93.6 & 91.2 & 94.4 & 92.9 & 92.1 & 83.4 & 62.7 & 79.3 & 94.3 \\
ISEAR & 44.7 & 61.8 & 57.9 & 66.8 & 54.5 & 72.0 & 53.8 & 59.9 & 56.7 & 51.0 & 58.1 & 59.0 \\
TREC & 43.7 & 63.8 & 61.2 & 72.4 & 59.6 & 77.4 & 70.0 & 72.0 & 37.7 & 50.2 & 50.3 & 64.0 \\
MNLI & 46.8 & 81.8 & 82.7 & 81.1 & 79.1 & 82.5 & 84.3 & 79.3 & 67.0 & 47.6 & 74.4 & 83.5 \\
\midrule
\multicolumn{13}{l}{\textit{Ministral-3-8B}} \\
SST-2 & 89.7 & 90.6 & 90.6 & 91.1 & 90.8 & 93.9 & 92.6 & 91.8 & 74.2 & 85.8 & 91.6 & 92.5 \\
ISEAR & 61.9 & 69.4 & 69.4 & 71.0 & 67.8 & 72.7 & 69.0 & 67.5 & 60.5 & 56.4 & 65.0 & 70.2 \\
TREC & 53.6 & 62.3 & 59.8 & 66.4 & 60.2 & 79.5 & 58.5 & 72.5 & 55.2 & 55.8 & 56.2 & 65.8 \\
MNLI & 57.9 & 61.8 & 61.1 & 64.1 & 63.9 & 78.5 & 56.1 & 63.8 & 42.0 & 44.7 & 64.6 & 69.9 \\
\midrule
\multicolumn{13}{l}{\textit{Gemma-3-12B}} \\
SST-2 & 92.0 & 92.7 & 92.6 & 92.7 & 92.8 & 94.8 & 93.8 & 93.2 & 50.3 & 92.1 & 92.4 & 93.4 \\
ISEAR & 66.1 & 69.3 & 69.4 & 70.3 & 69.0 & 72.8 & 69.5 & 68.8 & 14.2 & 66.8 & 67.5 & 71.3 \\
TREC & 63.8 & 71.1 & 66.5 & 71.4 & 72.4 & 77.3 & 70.8 & 72.1 & 19.3 & 64.1 & 66.1 & 74.7 \\
MNLI & 73.4 & 74.3 & 74.6 & 75.3 & 74.3 & 82.7 & 79.9 & 76.3 & 33.5 & 72.8 & 73.8 & 80.9 \\
\midrule
\multicolumn{13}{l}{\textit{Qwen3-14B}} \\
SST-2 & 67.9 & 92.5 & 92.5 & 92.9 & 74.5 & 95.1 & 91.6 & 92.8 & 85.5 & 69.5 & 91.1 & 82.5 \\
ISEAR & 47.4 & 67.7 & 67.2 & 70.1 & 53.0 & 70.9 & 62.9 & 65.8 & 55.2 & 46.2 & 62.8 & 59.3 \\
TREC & 60.4 & 66.3 & 66.7 & 59.0 & 61.0 & 77.3 & 68.5 & 69.4 & 27.0 & 59.0 & 61.5 & 69.6 \\
MNLI & 67.0 & 81.8 & 80.2 & 84.4 & 73.6 & 86.3 & 72.1 & 84.3 & 67.6 & 66.9 & 81.9 & 76.5 \\
\midrule
\multicolumn{13}{l}{\textit{Qwen3-32B}} \\
SST-2 & 69.1 & 91.0 & 80.7 & 90.8 & 72.9 & 94.8 & 93.8 & 93.8 & 88.9 & 76.5 & 92.6 & 85.1 \\
ISEAR & 51.2 & 70.2 & 69.0 & 68.3 & 59.1 & 71.2 & 70.5 & 65.4 & 61.3 & 59.4 & 64.5 & 65.0 \\
TREC & 57.6 & 67.3 & 70.8 & 69.9 & 63.5 & 82.8 & 76.1 & 75.1 & 62.6 & 60.4 & 62.1 & 70.9 \\
MNLI & 70.5 & 76.1 & 75.9 & 77.2 & 70.7 & 80.7 & 70.5 & 80.1 & 74.3 & 68.2 & 84.2 & 76.9 \\
\bottomrule
\end{tabular}
\caption{Worst-format accuracy (\%) per model and dataset for classification, i.e., the worst of 20 formats of a held-out template, averaged over the cell's four templates. Full, Cheap, Seq.: ShotAlign (one-layer full build, one-layer cheap build and sequential). MeanA.: MeanAlign, the per-format correction alone, at its own dev-selected layer. CC: contextual calibration. BC: Batch Calibration on the test batch. Ens.\,20: ensemble of all 20 formats. }
\label{tab:worst-cls}
\end{table*}

\end{document}